\documentclass{article}

\usepackage{arxiv}

\usepackage[utf8]{inputenc}
\usepackage[T1]{fontenc}
\usepackage{amsmath,amssymb}
\usepackage{microtype}
\usepackage[hyphens]{url}
\usepackage{graphicx}
\usepackage{booktabs}
\usepackage{multirow}
\usepackage[flushleft]{threeparttable}
\usepackage{algorithm}
\usepackage{algorithmic}
\usepackage{caption}
\usepackage{placeins}
\usepackage[hidelinks]{hyperref}
\hypersetup{
  pdftitle={VISTA: Efficient Multi-Teacher On-Policy Distillation for Large Language Models via Routing-Preserving Importance Sampling},
  pdfauthor={Lingyuan Liu, Mengxiang Zhang}
}

\newtheorem{theorem}{Theorem}
\newtheorem{proposition}{Proposition}
\newtheorem{corollary}{Corollary}

\newenvironment{proof}[1][Proof]{\par\noindent\textbf{#1.}\ }{\hfill$\square$\par\medskip}

\newcommand{\sg}{\operatorname{sg}}
\title{VISTA: Efficient Multi-Teacher On-Policy Distillation for Large Language Models via Routing-Preserving Importance Sampling}
\author{%
  Lingyuan Liu \\
  Independent Researcher \\
  \texttt{ly.liu@my.cityu.edu.hk}
  \And
  Mengxiang Zhang\thanks{Corresponding author.} \\
  The University of Hong Kong \\
  \texttt{mxzhang6@connect.hku.hk}
}

\begin{document}

\maketitle

\begin{abstract}
Multi-teacher on-policy distillation transfers complementary capabilities from domain-specialized large language model teachers into a single student. However, existing hard-routing methods supervise each trajectory with only one teacher, while exact teacher-pool aggregation requires inference cost that grows linearly with the pool size. We introduce VISTA, a routing-preserving importance-sampling framework for scalable multi-teacher on-policy distillation of large language models. VISTA formulates a domain-conditioned teacher-pool objective that retains the routed specialist as the primary supervisor while assigning a small aggregation mass to counterfactual teachers. To optimize this objective efficiently, VISTA always evaluates the routed teacher and estimates the remaining pool correction through an importance-weighted auxiliary-teacher query. By using the routed teacher as a control variate, VISTA yields a conditionally unbiased estimator of the detached exact-pool update while requiring only $(1+p)$ teacher evaluations in expectation, independent of the teacher-pool size. We further introduce a variance-adaptive proposal that allocates auxiliary-teacher queries according to historical teacher-score residuals, and establish a theoretical connection between these residuals and the directional discrepancy induced by hard routing. Experiments with three-specialist pools across three capability domains, three model families, five query probabilities, and four domain mixtures show that VISTA improves multi-domain capability integration, attaining 97.3\% of exact-pool average recovery on Qwen2.5 with 1.50 versus 3 teacher evaluations per rollout.
\end{abstract}

\section{Introduction}\label{sec:intro}
Knowledge distillation (KD) transfers a teacher's capabilities into a compact student \cite{hinton2015distilling,kim2016sequence,hsieh2023distilling}. Fixed-trajectory KD can expose autoregressive students to a train--inference mismatch, whereas on-policy distillation (OPD) scores student-generated rollouts and therefore supervises the states visited at inference \cite{agarwal2024policy,song2026survey}. Reverse Kullback--Leibler (KL) divergence provides a mode-seeking, score-function update from this dense token-level feedback \cite{gu2023minillm}.

In practical OPD, a single teacher rarely provides the strongest supervision in every domain. Multi-teacher OPD (MOPD), which integrates domain specialists or checkpoints from different post-training stages, has consequently become a practical capability-integration strategy. MiMo develops and deploys domain-routed MOPD \cite{ma2026mopd,xiao2026mimo}; GLM-5 distills across sequential post-training stages \cite{zeng2026glm}; and DeepSeek-V4 scales distillation to a large specialist pool \cite{deepseekai2026deepseekv4}. These systems generally route each prompt to one teacher according to its domain or provenance.

\begin{figure}[t]
\centering
\includegraphics[width=0.56\linewidth]{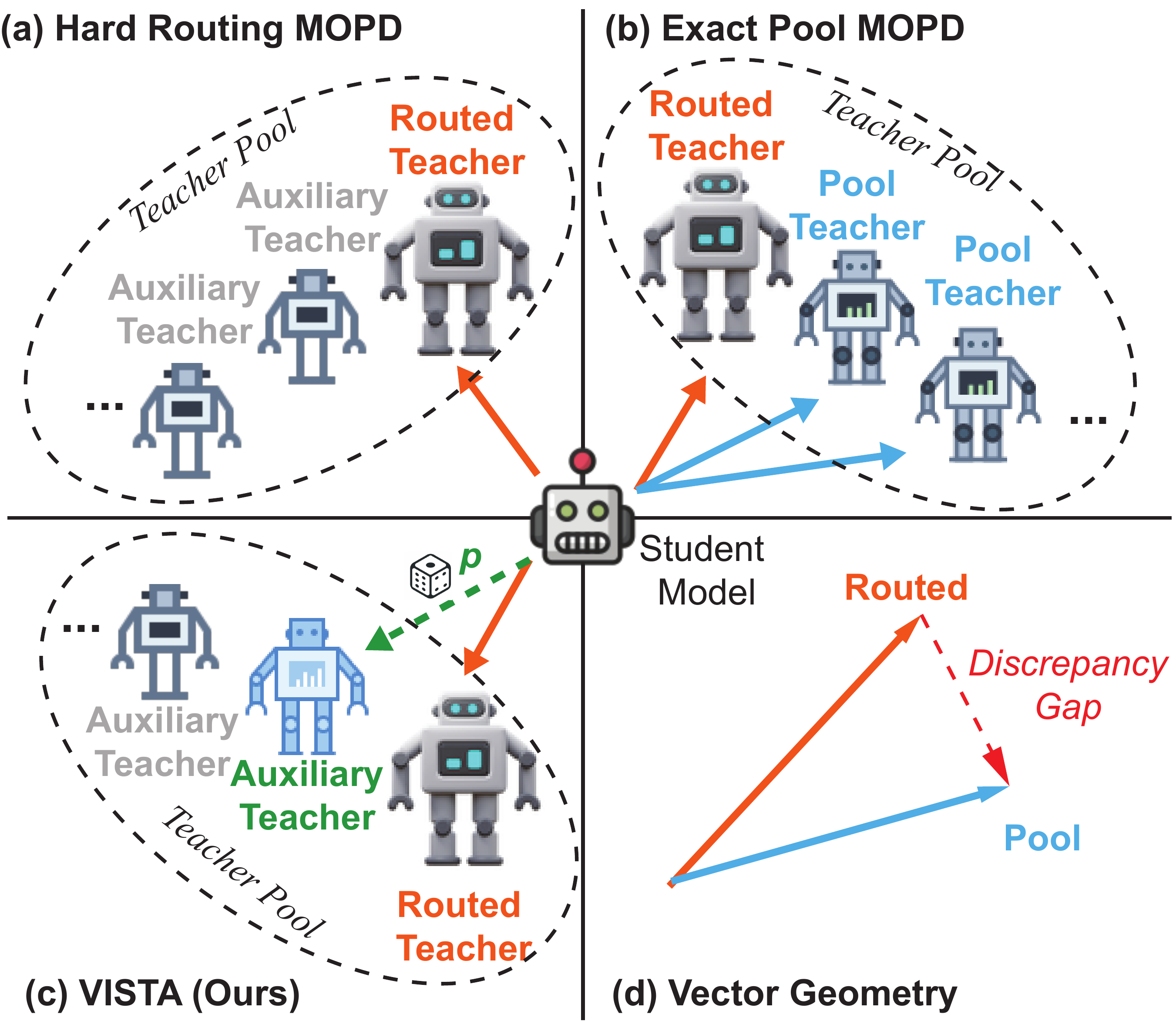}
\caption{\textbf{Hard routing, exact-pool MOPD, and VISTA.} (a) Hard routing queries only the routed specialist $\pi_{r_x}$. (b) Exact Pool evaluates all $K$ teachers per rollout. (c) VISTA always queries $\pi_{r_x}$ and samples one auxiliary teacher with probability $p$, using $1+p$ expected queries. (d) The discrepancy $B_d=\|g_{d,r(d)}-\bar g_d\|_2^2$ between the routed and pool directions.}
\label{fig:overview}
\end{figure}

Hard routing guarantees relevant specialist supervision but discards every non-routed teacher's score on the same trajectory \cite{wu2021one}. We formalize the resulting gap as the \emph{route-direction discrepancy} $B_d$, which compares the routed update with the direction induced by a routing-preserving pool (Section~\ref{subsec:diagnostic}, Fig.~\ref{fig:overview}). An exact pool retains mass $1-\rho$ on the routed specialist and assigns mass $\rho$ to counterfactual teachers. It tests whether cross-teacher supervision improves capability integration, but its $K$ teacher evaluations per rollout are impractical for large pools.

This directional discrepancy motivates \textbf{VISTA}, short for Variance-Reduced Importance-Sampled Teacher Aggregation. VISTA always evaluates the routed teacher and, with probability $p$, importance-weights one auxiliary teacher's residual relative to the routed score. The resulting estimator preserves the exact-pool detached OPD direction in expectation while using only $1+p$ teacher evaluations, independent of $K$ as a query-count statement.

VISTA further builds a history-based proposal from routed-to-auxiliary residuals, with an exploration floor that preserves support. These residuals both determine teacher-selection variance and bound $B_d$, linking the diagnostic to adaptive allocation. Our contributions are: (i) a routing-preserving pool objective and conditionally unbiased sparse estimator; (ii) a variance-adaptive proposal with discrepancy and unbiasedness guarantees; and (iii) an experimental program spanning three capability domains, three teacher--student families, five query probabilities, and four domain mixtures, showing that VISTA improves average and worst-domain recovery over hard routing and strong OPD baselines at the default query budget while closely matching Exact-Pool fidelity and recovery on Qwen2.5 at about half of its teacher evaluations.

\section{Related Work}\label{sec:related}
\textbf{On-policy distillation.}
GKD established training on student rollouts scored by a teacher, while MiniLLM cast reverse-KL distillation as policy optimization \cite{agarwal2024policy,gu2023minillm}; subsequent variants improve stability or efficiency through skew divergences, replay, and contrastive objectives \cite{ko2024distillm,ko2025distillm}, and recent analyses identify sampled-token support failures and thinking-pattern mismatch \cite{fu2026revisiting,li2026rethinking}. Selective OPD instead modulates supervision across token positions. TA-OPD estimates teachability from teacher--student disagreement and support compatibility, retaining only high-teachability positions in the OPD loss \cite{wang2026not}, and DemoPSD similarly modulates a self-distillation signal by teacher--student disagreement \cite{li2026demopsd}. TA-OPD therefore filters the token-level signal, whereas VISTA operates along the teacher-index dimension and preserves the target pool direction through importance correction.

\textbf{Multi-teacher on-policy distillation.}
MOPD extends OPD to domain-routed specialists, as formalized and deployed in MiMo \cite{ma2026mopd,xiao2026mimo}, used for cross-stage or large-pool integration in GLM-5 and DeepSeek-V4 \cite{zeng2026glm,deepseekai2026deepseekv4}, and scaled to multi-domain OPD in Nemotron-Cascade 2 \cite{yang2026nemotron}; recent work further diagnoses tool-call boundary drift within multi-teacher pipelines \cite{shen2026topkmissesdecisiontoolcall}. At the objective level, ExOPD scales the teacher-derived implicit reward beyond its standard weight via reward extrapolation, allowing the student to move beyond the teacher distribution \cite{yang2026learning}. Hard-routed MOPD is closest to our problem setting, but assigns one teacher to each trajectory and omits counterfactual teacher scores on that rollout; ExOPD changes the strength and target of the distillation signal, whereas VISTA retains the routed specialist and estimates a routing-preserving multi-teacher direction through importance-corrected auxiliary queries.

\textbf{Stochastic teacher selection and Monte Carlo estimation.}
Earlier multi-teacher KD samples or learns to select experts per instance \cite{xiang2020learning,yuan2021reinforced}. Importance sampling, control variates, and adaptive proposals are classical Monte Carlo tools \cite{mcbook,bugallo2017adaptive}. VISTA specializes them to routed MOPD: the routed teacher is an always-observed control variate, and historical residuals allocate sparse auxiliary queries without evaluating the full pool.

\section{Problem Formulation and Diagnostic}\label{sec:formulation}

\subsection{Multi-Teacher On-Policy Distillation}\label{subsec:mopd}
Let $\mathcal{M}=\{1,\ldots,M\}$ denote capability domains, with $d\sim p_{\mathcal{M}}$ and prompt $x\sim\mathcal{D}_d$. A pool $\mathcal{P}=\{\pi_1,\ldots,\pi_K\}$ supplies $K$ teachers. A router selects the teacher index $r_x=r(x,d)$ for each prompt. Our experiments use domain-level routing $r_x=r(d)$; for tag-free inputs, a prompt-level router fixes $r_x$, pool weights, and proposal from $x$ prior to the auxiliary draw (Appendix~\ref{app:inputs}). The student generates a length-$T$ trajectory $y\sim\pi_\theta(\cdot\mid x)$, with token state $s_t=(x,y_{<t})$.

Hard-routed MOPD trains with the sampled-token OPD semi-gradient associated with the trajectory-level objective
{\small
\begin{equation}\label{eq:hr_objective}
\begin{aligned}
\mathcal L_{\mathrm{HR}}(\theta)
&=\mathbb E_{d,x,y}\!\Bigg[\frac{1}{T}\sum_{t=1}^{T}
D_{\mathrm{KL}}\!\Bigl(\pi_\theta(\cdot\mid s_t)\\[-2pt]
&\hspace{8.2em}\big\|\,\pi_{r_x}(\cdot\mid s_t)\Bigr)\Bigg].
\end{aligned}
\end{equation}
}
The expectation is over domains, prompts, and student rollouts. Let $\ell_{j,t}=\log\pi_j(y_t\mid s_t)$ and $\psi_t=\nabla_\theta\log\pi_\theta(y_t\mid s_t)$. Standard sampled-token OPD does not differentiate through trajectory generation; it weights $-\psi_t$ by the detached advantage $\ell_{r_x,t}-\log\pi_\theta(y_t\mid s_t)$ \cite{agarwal2024policy,gu2023minillm}. Each step therefore applies the semi-gradient of a per-update surrogate under the frozen behavior policy; all subsequent unbiasedness statements concern this update actually computed by OPD.

\subsection{The Routing-Preserving Teacher-Pool Objective}\label{subsec:pool}
We retain the routed specialist as the primary supervisor and allocate total mass $\rho$ to counterfactual teachers:
{
\begin{equation}\label{eq:beta}
\beta_{x,j}=
\begin{cases}
1-\rho, & j=r_x,\\[2pt]
\rho\,\nu_{d,j}, & j\neq r_x,
\end{cases}
\quad
\nu_{d,r_x}=0,\quad \sum_{j\neq r_x}\nu_{d,j}=1.
\end{equation}
}
Here $1-\rho$ preserves routed supervision, while $\rho$ controls the total influence of non-routed teachers; $\nu_{d,j}$ distributes that mass within the auxiliary pool. Unless stated otherwise, $\nu_{d,j}=1/(K-1)$ for $j\neq r_x$, and $\rho$ is shared across domains. Exact-pool MOPD applies the same detached update associated with the pooled objective
{\small
\begin{equation}\label{eq:pool_objective}
\begin{aligned}
\mathcal L_{\mathrm{Pool}}(\theta)
&=\mathbb E_{d,x,y}\!\Bigg[\frac{1}{T}\sum_{t=1}^{T}\sum_{j=1}^{K}\beta_{x,j}\\[-2pt]
&\quad D_{\mathrm{KL}}\!\left(\pi_\theta(\cdot\mid s_t)
\,\middle\|\,\pi_j(\cdot\mid s_t)\right)\Bigg].
\end{aligned}
\end{equation}
}
Its pooled log-score and detached advantage are
{
\begin{equation}\label{eq:pool_score}
m_{x,t}=\sum_{j=1}^{K}\beta_{x,j}\ell_{j,t},
\qquad
A_{x,t}^{\mathrm{Pool}}=m_{x,t}-\log\pi_\theta(y_t\mid s_t).
\end{equation}
}
The weighted reverse-KL loss has a geometric teacher barycenter (Proposition~\ref{prop:barycenter}), so score aggregation defines a normalized distributional target rather than an ad hoc probability average. Its state-dependent normalizer is independent of the sampled token and therefore acts as a baseline in expectation.

Hard routing is the $\rho=0$ boundary of this objective family. This distinction separates two empirical questions. The \emph{premise test} compares exact-pool training with hard routing to determine whether counterfactual supervision is useful. Only then does the \emph{estimator test} compare sparse estimators of the exact-pool direction: an efficient estimator is immaterial if its target objective does not improve integration.

\subsection{Diagnosing Hard-Routing Directional Discrepancy}\label{subsec:diagnostic}
For domain $d$, define the teacher-specific direction, pool direction, and their discrepancy (with the expectation also averaging token positions). Under domain-level routing, $\beta_{d,j}$ denotes the shared value of $\beta_{x,j}$:
{\small
\begin{align}
g_{d,j}&=-\mathbb E\!\left[
\bigl(\ell_{j,t}-\log\pi_\theta(y_t\mid s_t)\bigr)\psi_t\,\middle|\,d\right],
&\bar g_d&=\sum_{j=1}^{K}\beta_{d,j}g_{d,j},\nonumber\\
B_d&=\left\|g_{d,r(d)}-\bar g_d\right\|_2^2.&&\label{eq:route_discrepancy}
\end{align}
}
$B_d$ vanishes when the routed and pool directions agree. It compares two objectives' updates rather than an estimator with its estimand; we therefore call it a discrepancy, not estimator bias. Direct computation requires all teachers, but $B_d$ is controlled by routed-to-auxiliary score residuals
{
\begin{equation}\label{eq:residual}
\Delta_{x,j,t}=\ell_{j,t}-\ell_{r_x,t},
\qquad
c_{x,t}=\sum_{j\neq r_x}\beta_{x,j}\,\Delta_{x,j,t}.
\end{equation}
}
If $\|\psi_t\|_2\leq G$, Proposition~\ref{prop:route_bound} gives
{\small
\begin{align}\label{eq:route_bound_main}
B_d&\leq G^2\mathbb E[c_{x,t}^2\mid d]\nonumber\\
&\leq G^2\rho\,\mathbb E\!\left[
\sum_{j\neq r_x}\beta_{x,j}\Delta_{x,j,t}^2\,\middle|\,d\right].
\end{align}
}
The bound has two operational consequences: residuals measured during an auxiliary query provide a parameter-free proxy for the omitted direction, and their historical magnitudes identify teachers likely to dominate the counterfactual correction, directly motivating Section~\ref{subsec:adaptive}. Our estimator analysis evaluates whether residual-adaptive allocation improves agreement with the exact-pool gradient throughout training.

\section{The VISTA Method}\label{sec:method}
VISTA estimates the exact-pool detached direction while preserving routed supervision. It always evaluates the routed teacher and sparsely queries one auxiliary teacher using a history-adaptive proposal. The routed score acts as a control variate, while importance correction recovers the missing pool contribution in expectation.

\subsection{Random-Teacher and Plain Importance-Sampling Estimators}\label{subsec:baselines}
For $J\sim\beta_x$, random-teacher (RT) uses $\widehat m^{\mathrm{RT}}_{x,t}=\ell_{J,t}$. For any full-support proposal $q_x$, plain importance sampling (IS) uses
{\small
\begin{equation}\label{eq:is_estimator}
J\sim q_x,\qquad
\widehat m^{\mathrm{IS}}_{x,t}=\frac{\beta_{x,J}}{q_x(J)}\ell_{J,t}.
\end{equation}
}
Both are unbiased for Eq.~\eqref{eq:pool_score} with one query. RT, however, does not guarantee supervision from the routed specialist and estimates the complete teacher score from a randomly selected model. Plain IS permits a different proposal but scales the absolute log-score by $\beta_{x,J}/q_x(J)$; rare teachers or proposal mismatch can therefore produce large updates. These estimators motivate VISTA's use of the always-observed routed teacher as a control variate and its importance-weighted estimation of only the missing residual correction.

\subsection{Routed-Teacher Control-Variate Estimator}\label{subsec:cv}
VISTA always queries the routed teacher. It draws $Z\sim\mathrm{Bernoulli}(p)$ and, when $Z=1$, samples an auxiliary teacher $J\sim q_x$ over $j\neq r_x$, where $q_x$ is constructed from historical routed-to-auxiliary residuals as described in Section~\ref{subsec:adaptive}. The score estimator is
{
\begin{equation}\label{eq:vista_estimator}
\widehat m_{x,t}^{\mathrm{VISTA}}=\ell_{r_x,t}+\frac{Z}{p}\,\frac{\beta_{x,J}}{q_x(J)}\bigl(\ell_{J,t}-\ell_{r_x,t}\bigr).
\end{equation}
}
Its detached advantage and minimization loss are
{\small
\begin{align}
\widehat A_{x,t}^{\mathrm{VISTA}}&=\widehat m_{x,t}^{\mathrm{VISTA}}-\log\pi_\theta(y_t\mid s_t),\label{eq:vista_advantage}\\
\widehat{\mathcal{L}}_{\mathrm{VISTA}}(\theta)&=-\frac{1}{T}\sum_{t=1}^{T}\sg\bigl[\widehat A_{x,t}^{\mathrm{VISTA}}\bigr]\log\pi_\theta(y_t\mid s_t),\label{eq:vista_loss}
\end{align}
}
where $\sg$ stops gradients. The resulting detached gradient is
{
\begin{equation}\label{eq:vista_gradient}
\widehat g^{\mathrm{VISTA}}
=-\frac{1}{T}\sum_{t=1}^{T}\sg[\widehat A_{x,t}^{\mathrm{VISTA}}]\psi_t.
\end{equation}
}
Averaging over $Z$ and $J$ adds the weighted auxiliary residuals to the routed score and recovers $m_{x,t}$. Theorem~\ref{thm:unbiased} lifts this identity to Eq.~\eqref{eq:vista_gradient} and history-adaptive proposals.

Eq.~\eqref{eq:vista_estimator} uses the routed score as a control variate: the deterministic term provides the relevant specialist signal, and only the missing counterfactual correction is randomized. Routed-to-auxiliary residuals may be substantially smaller than the corresponding absolute log-scores, although VISTA does not require this condition for correctness. Algorithm~\ref{alg:vista_main} gives one iteration. Appendix~\ref{app:algorithm} specifies batching, cold start, and distributed teacher serving.

\begin{algorithm}[t]
\small
\caption{One VISTA training iteration}\label{alg:vista_main}
\begin{algorithmic}[1]
\STATE Sample $d,x$; roll out $y\sim\pi_\theta(\cdot\mid x)$
\STATE Evaluate $\ell_{r_x,t}$ for all $t$; draw $Z\sim\mathrm{Bernoulli}(p)$
\IF{$Z=1$}
    \STATE Draw $J\sim q_d$ and evaluate $\ell_{J,t}$
\ENDIF
\STATE Form Eq.~\eqref{eq:vista_estimator} (zero correction if $Z=0$)
\STATE Descend $\nabla_\theta\widehat{\mathcal L}_{\mathrm{VISTA}}$
\IF{$Z=1$}
    \STATE Update $V_{d,J}$ from the observed squared residual
\ENDIF
\STATE Periodically rebuild $q_d$ from $\{V_{d,j}\}$
\end{algorithmic}
\end{algorithm}

\subsection{Adaptive Counterfactual Query Allocation}\label{subsec:adaptive}
VISTA allocates auxiliary-teacher queries using historical routed-to-auxiliary score residuals. Conditioned on a sampled token, the correction second moment is
{
\begin{equation}\label{eq:second_moment}
\frac{1}{p}\sum_{j\neq r_x}\frac{\beta_{x,j}^2\,\Delta_{x,j,t}^2}{q_x(j)}.
\end{equation}
}
The tokenwise variance-optimal oracle therefore assigns more mass to teachers with a large weighted residual:
$q_x^*(j)\propto\beta_{x,j}|\Delta_{x,j,t}|$ (Theorem~\ref{thm:optimal_proposal}). This oracle is unavailable before querying the teachers and would defeat sparse training if evaluated exactly. VISTA constructs its practical proposal from quantities already revealed by earlier auxiliary calls. Specifically, VISTA maintains an exponential moving average for each domain--teacher pair, updated only when $j$ is queried:
{\small
\begin{equation}\label{eq:ema_update}
V_{d,j}^{(n)}=\gamma\,V_{d,j}^{(n-1)}+(1-\gamma)\,\frac{1}{T}\sum_{t=1}^{T}\Delta_{x,j,t}^2.
\end{equation}
}
Using the previous table, VISTA constructs its proposal as
{\small
\begin{equation}\label{eq:adaptive_proposal}
\widetilde q_d^{(n)}(j)=\frac{\beta_{d,j}\bigl(\sqrt{V_{d,j}^{(n-1)}}+\delta\bigr)}{\sum_{k\neq r_x}\beta_{d,k}\bigl(\sqrt{V_{d,k}^{(n-1)}}+\delta\bigr)},
\end{equation}
\begin{equation}\label{eq:floor}
q_d^{(n)}(j)=(1-\epsilon_q)\,\widetilde q_d^{(n)}(j)+\epsilon_q\,\frac{1}{K-1}.
\end{equation}
}
The square root converts the squared-residual statistic to the scale of the oracle magnitude. The offset $\delta>0$ stabilizes cold entries, while the floor $\epsilon_q>0$ gives
$q_d^{(n)}(j)\geq\epsilon_q/(K-1)$ so that every counterfactual teacher remains reachable under nonstationarity. VISTA initializes $V_{d,j}=v_0>0$, uses uniform sampling during a short warm-up, and periodically rebuilds the sampling table. Crucially, $q_d^{(n)}$ uses only iteration-$n-1$ statistics and is fixed before the current $J$ is drawn; adaptation therefore changes variance but not conditional expectation.

\subsection{Computational Complexity}\label{subsec:complexity}
Let $C_S$ denote the student rollout cost and $C_T$ the cost of one teacher evaluation per rollout. The methods above satisfy
{\small
\begin{equation}\label{eq:cost}
\begin{aligned}
C_{\mathrm{HR}}&=C_S+C_T, &
C_{\mathrm{Pool}}&=C_S+K\,C_T,\\
C_{\mathrm{RT}}&=C_{\mathrm{IS}}=C_S+C_T, &
\mathbb{E}[C_{\mathrm{VISTA}}]&=C_S+(1+p)\,C_T.
\end{aligned}
\end{equation}
}
Thus VISTA uses $1+p$ expected teacher queries per rollout for any $K$, whereas residual state is $O(MK)$, domain-proposal refresh is $O(K)$, and wall-clock latency also reflects teacher residency and microbatching (Appendix~\ref{app:pool_size}; measured $K{=}3$ runtimes in Section~\ref{subsec:efficiency_robustness}).

\section{Theoretical Analysis}\label{sec:theory}
We establish four properties: the distribution represented by the pool objective, the relation between routing discrepancy and residuals, conditional unbiasedness under adaptive queries, and the tokenwise variance-optimal oracle proposal. Following standard sampled-token OPD, all results concern the detached update actually used in training, not differentiation through trajectory generation. Define
{\small
\begin{equation}\label{eq:pool_gradient}
g_{\mathrm{Pool}}(\theta)=-\mathbb E\!\left[\frac{1}{T}\sum_{t=1}^{T}
\sg\!\left[m_{x,t}-\log\pi_\theta(y_t\mid s_t)\right]\psi_t\right].
\end{equation}
}
where the expectation is over domains, prompts, and student-generated trajectories.

\begin{proposition}\label{prop:barycenter}
\textbf{(Pool barycenter)} If every teacher has positive support on finite vocabulary $\mathcal V$, then, for fixed $x$ and $s_t$, the unique minimizer of the weighted token loss over distributions $q\in\Delta(\mathcal V)$ is
{\small
\begin{equation}\label{eq:pool_barycenter}
\pi_{\beta_x}(v\mid s_t)=\frac{\prod_{j=1}^{K}\pi_j(v\mid s_t)^{\beta_{x,j}}}{\sum_{u\in\mathcal{V}}\prod_{j=1}^{K}\pi_j(u\mid s_t)^{\beta_{x,j}}}.
\end{equation}
}
\end{proposition}

Thus the pool target is a domain-conditioned geometric aggregation, not an arithmetic probability mixture. Its log normalizer depends on the state but not on the sampled token, so its expected score-function contribution is zero.

\begin{proposition}\label{prop:route_bound}
\textbf{(Residual discrepancy bound)} If $\|\psi_t\|_2\leq G$ almost surely, then
{\small
\begin{align}\label{eq:route_bound}
B_d&\leq G^2\mathbb E[c_{x,t}^2\mid d]\nonumber\\
&\leq G^2\rho\,\mathbb E\!\left[
\sum_{j\neq r_x}\beta_{x,j}\Delta_{x,j,t}^2\,\middle|\,d\right].
\end{align}
}
\end{proposition}

The first inequality follows from Jensen's inequality and the score-function bound; weighted Cauchy--Schwarz gives the second. The result justifies the residual statistic as a diagnostic, while making no claim that the pool direction is always preferable to hard routing.

\begin{theorem}\label{thm:unbiased}
\textbf{(Conditional unbiasedness)} Let $\mathcal H_n$ contain the history and current rollout before the auxiliary draw. If $q_n$ is $\mathcal H_n$-measurable and $q_n(j)>0$ for every $j\neq r_x$ with $\beta_{x,j}>0$, then for $p\in(0,1]$,
{\small
\begin{align}
\mathbb E[\widehat m_{x,t}^{\mathrm{VISTA}}\mid\mathcal H_n]
&=m_{x,t},\label{eq:score_unbiased_main}\\
\mathbb E[\widehat g_n^{\mathrm{VISTA}}\mid\mathcal F_{n-1}]
&=g_{\mathrm{Pool}}(\theta_n),\label{eq:gradient_unbiased}
\end{align}
}
where $\mathcal{F}_{n-1}$ is the training history before sampling the current rollout.
\end{theorem}

The theorem permits arbitrary history-based adaptation. It requires only that the proposal be fixed before the current auxiliary draw and retain support; Eq.~\eqref{eq:floor} enforces both conditions.

\begin{theorem}\label{thm:optimal_proposal}
\textbf{(Tokenwise variance-optimal oracle proposal)} Let
$\mathcal S_{x,t}=\{j\neq r_x:\beta_{x,j}|\Delta_{x,j,t}|>0\}$ be nonempty. Then the proposal minimizing Eq.~\eqref{eq:second_moment} is
{\small
\begin{equation}\label{eq:optimal_proposal}
q_x^*(j)=\frac{\beta_{x,j}\,|\Delta_{x,j,t}|}{\sum_{k\in\mathcal{S}_{x,t}}\beta_{x,k}\,|\Delta_{x,k,t}|}.
\end{equation}
}
\end{theorem}

This classical importance-sampling oracle \cite{mcbook} minimizes conditional variance for a single token rather than a full trajectory. Because VISTA draws one auxiliary teacher per rollout, Eq.~\eqref{eq:ema_update} serves as a sequence-level historical RMS proxy (Appendix~\ref{app:proof_proposal}), while Theorem~\ref{thm:unbiased} preserves exact conditional unbiasedness.

\begin{corollary}\label{cor:convergence}
\textbf{(Stochastic convergence)} If $g_{\mathrm{Pool}}=\nabla F$ for $L$-smooth $F\geq F_\star$ and the conditional variance is at most $\sigma_{\mathrm R}^2+\sigma_{\mathrm T}^2/p$, then for $0<\eta\leq1/L$,
{\small
\begin{equation}\label{eq:convergence_bound}
\frac{1}{N}\sum_{n=0}^{N-1}\mathbb{E}\bigl\|\nabla F(\theta_n)\bigr\|_2^2
\leq
\frac{2\bigl(F(\theta_0)-F_\star\bigr)}{\eta N}
+
L\eta\Bigl(\sigma_{\mathrm{R}}^2+\frac{\sigma_{\mathrm{T}}^2}{p}\Bigr).
\end{equation}
}
\end{corollary}

The corollary is a standard non-convex stochastic-gradient result rather than a novelty claim; it exposes the cost--variance trade-off controlled by $p$ and the proposal constant $\sigma_{\mathrm T}^2$, and it is conditional on the assumption $g_{\mathrm{Pool}}=\nabla F$, which need not hold exactly for the evolving-behavior semi-gradient. Appendix~\ref{app:proofs} provides complete proofs.

\begin{table}[t]
\small
\centering
\setlength{\tabcolsep}{1.5pt}
\begin{threeparttable}
\caption{Multi-domain capability integration across model families. Best student results within each family are \textbf{bold}.}
\label{tab:main_results}
\begin{tabular}{llccccccccccc}
\toprule
& & \multicolumn{3}{c}{\textbf{IF (WR \%)}} &
\multicolumn{3}{c}{\textbf{Math (Pass@1)}} &
\multicolumn{3}{c}{\textbf{Code (Pass@1)}} &
\multicolumn{2}{c}{\textbf{Capability Recovery}} \\
\cmidrule{3-5}\cmidrule{6-8}\cmidrule{9-11}\cmidrule{12-13}
\textbf{Family} & \textbf{Method} &
\textit{Evol-Inst} & \textit{UltraFeed} & \textit{Raw} &
\textit{MATH} & \textit{GSM8K} & \textit{Raw} &
\textit{HEval} & \textit{MBPP} & \textit{Raw} &
$\mathbf{R_{\mathrm{avg}}}\uparrow$ & $\mathbf{R_{\mathrm{worst}}}\uparrow$ \\
\midrule
\multirow{6}{*}{Qwen2.5} & SFT & 28.0 & 37.2 & 32.6 & 25.1 & 55.0 & 40.1 & 42.1 & 63.7 & 52.9 & $0.000(0)$ & $0.000(0)$ \\
 & OPD & 44.2 & 58.2 & 51.2 & 27.5 & 59.7 & 43.6 & 44.5 & 64.0 & 54.3 & $0.214(2)$ & $0.084(7)$ \\
 & Hard MOPD & 51.4 & 60.6 & 56.0 & 30.0 & 63.3 & 46.7 & 48.0 & 65.3 & 56.6 & $0.336(7)$ & $0.214(2)$ \\
 & ExOPD & 47.0 & 59.6 & 53.3 & 32.3 & 65.8 & 49.1 & 51.8 & 66.0 & 58.9 & $0.388(2)$ & $0.291(1)$ \\
 & TA-OPD & 45.1 & 58.5 & 51.8 & 28.6 & 59.9 & 44.2 & 45.7 & 64.1 & 54.9 & $0.241(3)$ & $0.129(6)$ \\
 & VISTA & \textbf{53.3} & \textbf{63.4} & \textbf{58.4} & \textbf{32.9} & \textbf{65.9} & \textbf{49.4} & \textbf{52.4} & \textbf{66.7} & \textbf{59.6} & $\mathbf{0.445(1)}$ & $\mathbf{0.303(3)}$ \\
\midrule
\multirow{6}{*}{Qwen2} & SFT & 26.1 & 35.6 & 30.9 & 23.5 & 50.7 & 37.1 & 37.2 & 47.1 & 42.1 & $0.000(0)$ & $0.000(0)$ \\
 & OPD & 41.8 & 55.4 & 48.6 & 25.1 & 55.3 & 40.2 & 40.9 & 49.5 & 45.2 & $0.224(1)$ & $0.089(2)$ \\
 & Hard MOPD & 48.3 & 58.5 & 53.4 & 27.6 & 59.0 & 43.3 & 43.1 & 50.9 & 47.0 & $0.320(3)$ & $0.139(3)$ \\
 & ExOPD & 44.1 & 56.3 & 50.2 & 30.3 & \textbf{61.2} & 45.8 & 45.1 & 50.3 & 47.7 & $0.329(3)$ & $0.163(2)$ \\
 & TA-OPD & 43.9 & 55.6 & 49.8 & 25.2 & 55.9 & 40.6 & 42.7 & 49.4 & 46.0 & $0.246(2)$ & $0.112(1)$ \\
 & VISTA & \textbf{51.0} & \textbf{60.4} & \textbf{55.7} & \textbf{31.2} & 60.8 & \textbf{46.0} & \textbf{45.5} & \textbf{51.9} & \textbf{48.7} & $\mathbf{0.390(2)}$ & $\mathbf{0.192(3)}$ \\
\midrule
\multirow{6}{*}{Gemma 2} & SFT & 31.7 & 53.5 & 42.6 & 21.3 & 34.7 & 28.0 & 25.8 & 43.5 & 34.7 & $0.000(0)$ & $0.000(0)$ \\
 & OPD & 48.4 & 74.5 & 61.4 & 23.9 & 41.7 & 32.8 & 28.9 & 44.8 & 36.9 & $0.243(4)$ & $0.119(10)$ \\
 & Hard MOPD & 50.1 & 75.4 & 62.8 & 27.4 & 47.3 & 37.3 & 35.6 & 46.4 & 41.0 & $0.379(5)$ & $0.314(4)$ \\
 & ExOPD & 45.9 & 71.2 & 58.6 & 29.3 & 51.1 & 40.2 & 38.4 & 48.5 & 43.5 & $0.423(1)$ & $0.381(5)$ \\
 & TA-OPD & 50.4 & 75.6 & 63.0 & 28.3 & 47.1 & 37.7 & 36.6 & 46.9 & 41.7 & $0.398(1)$ & $0.325(4)$ \\
 & VISTA & \textbf{52.6} & \textbf{77.2} & \textbf{64.9} & \textbf{29.9} & \textbf{54.4} & \textbf{42.2} & \textbf{40.9} & \textbf{48.7} & \textbf{44.8} & $\mathbf{0.519(1)}$ & $\mathbf{0.476(4)}$ \\
\bottomrule
\end{tabular}
\begin{tablenotes}\small
\item \textit{Note:} Raw averages each domain's two benchmarks; HEval is HumanEval. IF uses Winning Rate (\%) under bidirectional LLM judging; Math and Code use Pass@1 (EvalPlus for Code). Entries are three-seed means, with recovery SDs ($\times 10^{-3}$) in parentheses, e.g., $0.445(1)=0.445\pm0.001$ (Tab.~\ref{tab:benchmark_sd}); SFT defines zero recovery.
\end{tablenotes}
\end{threeparttable}
\end{table}

\begin{figure}[t]
\centering
\includegraphics[width=\textwidth]{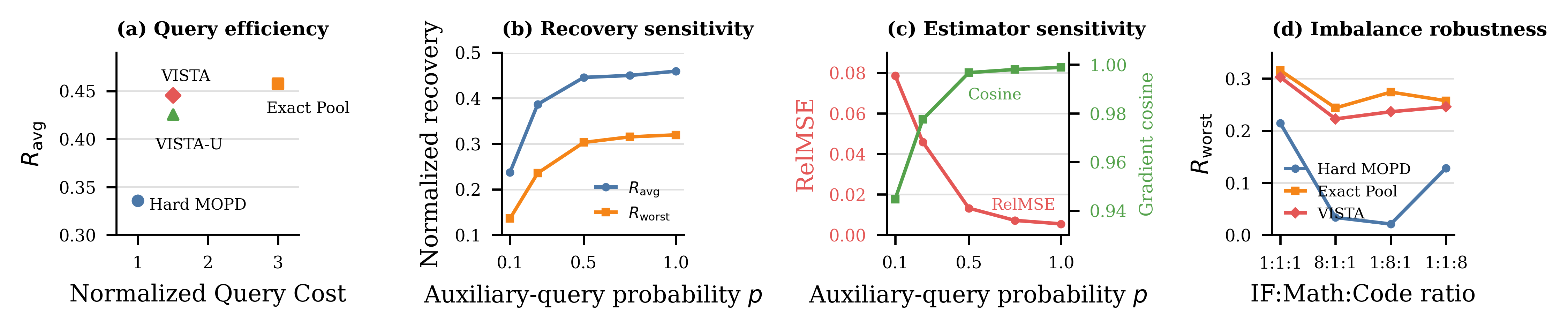}
\caption{\textbf{Query efficiency and robustness on Qwen2.5.} (a) Average normalized recovery versus Normalized Query Cost. (b) Average and worst-domain recovery versus auxiliary-query probability $p$. (c) Relative gradient MSE and gradient cosine similarity versus $p$. (d) Worst-domain recovery under domain-dominant mixtures. Means over three seeds.}
\label{fig:efficiency_robustness}
\end{figure}

\section{Experiments and Analysis}\label{sec:experiments}
Our experiments answer three questions that mirror the paper's claims: 1) whether the routing-preserving pool objective improves multi-domain capability integration, 2) whether VISTA estimates the Exact-Pool direction more accurately than alternative sparse estimators, and 3) whether VISTA retains the Exact-Pool advantage under restricted query budgets, varying query probabilities, and imbalanced domain mixtures.

\subsection{Experimental Setup}\label{subsec:experimental_setup}
\textbf{Base models and data.}
We evaluate three teacher--student families: Qwen2.5 (7B$\rightarrow$1.5B) \cite{qwen2025qwen25technicalreport}, Qwen2 (7B$\rightarrow$1.5B) \cite{yang2024qwen2technicalreport}, and Gemma 2 (9B$\rightarrow$2B) \cite{team2024gemma}. For each family, we construct a 60k-prompt multi-domain mixture comprising 20k instruction-following (IF) prompts from UltraChat200k \cite{ding2023enhancing}, 20k mathematical-reasoning prompts from MetaMathQA \cite{yu2023metamath}, and 20k code-generation prompts from WizardCoder Code Evol-Instruct \cite{luo2023wizardcoder,xu2024wizardlm}. Prompt IDs are fixed and shared by every method, and each prompt carries one label in $\{\mathrm{IF},\mathrm{Math},\mathrm{Code}\}$ that determines its routed teacher.

\textbf{Two-phase preparation.}
Training proceeds in two phases. In Phase~1, we fine-tune each student backbone on the complete balanced mixture and save the resulting \emph{Generalist SFT checkpoint}, from which every Phase-2 method is initialized. For single-teacher OPD, we fine-tune one generalist teacher on the complete mixture; for MOPD-based methods, we fine-tune three domain specialists on the IF, Math, and Code subsets. All teachers are frozen before distillation, the routing map sends each domain to its corresponding specialist, and the routing-preserving pool keeps mass $0.80$ on the routed teacher and $0.10$ on each counterfactual teacher ($\rho{=}0.20$).

\textbf{Methods and baselines.}
The multi-family study compares six student methods: SFT (the Phase-1 checkpoint), single-teacher OPD \cite{agarwal2024policy,gu2023minillm}, Hard MOPD \cite{ma2026mopd}, ExOPD \cite{yang2026learning}, TA-OPD \cite{wang2026not}, and VISTA. The estimator and efficiency studies then compare Exact Pool against its sparse estimators (Random Teacher, Plain IS, VISTA-U with a uniform auxiliary proposal, and VISTA with a history-adaptive proposal), while the sensitivity and imbalance studies vary the auxiliary-query probability and the domain mixture.

\textbf{Training and evaluation.}
Main-text experiments use LoRA \cite{hu2022lora} (rank $16$, scaling $32$, dropout $0.05$) and AdamW (learning rate $5{\times}10^{-5}$, cosine decay) for three epochs at an effective batch size of $128$; rollouts use temperature $0.8$ and top-$p$ $0.95$. We evaluate IF on WizardLM Evol-Instruct \cite{xu2024wizardlm} and UltraFeedback \cite{cui2023ultrafeedback} via bidirectional pairwise LLM judging with position swapping \cite{zheng2023judging}, using \texttt{gpt-3.5-turbo} for both reference responses and judging; Math on GSM8K \cite{cobbe2021training} and MATH \cite{hendrycks2021measuring}; and Code on HumanEval \cite{chen2021evaluating} and MBPP \cite{austin2021program} under EvalPlus \cite{liu2023your}. Each raw domain score averages its two benchmark scores. For domain $d$, the normalized recovery is $R_d=(S_d(\mathrm{method})-S_d(\mathrm{SFT}))/(S_d(\pi_{r(d)})-S_d(\mathrm{SFT}))$ (Tab.~\ref{tab:app_teacher_results}); $R_{\mathrm{avg}}$ averages $R_d$ over the three domains, and $R_{\mathrm{worst}}$ is their minimum. Main-text results report means over training seeds 42, 43, and 44.

\begin{table}[t]
\small
\centering
\setlength{\tabcolsep}{1.8pt}
\caption{Exact-Pool approximation and estimator fidelity on Qwen2.5 (final-checkpoint recovery and 100\% probe; SDs in Tab.~\ref{tab:seed_estimators}). RT, RelMSE, Cos, and Bias denote Random Teacher, relative gradient MSE, cosine similarity, and empirical relative bias. Best \textbf{bold}; second-best \underline{underlined}.}
\label{tab:estimator_analysis}
\begin{tabular}{lccccc}
\toprule
\textbf{Method} &
$\mathbf{R_{\mathrm{avg}}}\uparrow$ &
$\mathbf{R_{\mathrm{worst}}}\uparrow$ &
\textbf{RelMSE}$\downarrow$ &
\textbf{Cos}$\uparrow$ &
\textbf{Bias}$\downarrow$ \\
\midrule
Hard MOPD & .3358 & .2144 & .0739 & .9819 & .2673 \\
Exact Pool & \textbf{.4576} & \textbf{.3157} & \textbf{.0000} & \textbf{1.0000} & \textbf{.0000} \\
RT & .3607 & .2494 & .1310 & .9569 & .0307 \\
Plain IS & .3743 & .2550 & .3760 & .8316 & .0496 \\
VISTA-U & .4256 & .2872 & .0308 & .9887 & .0125 \\
VISTA & \underline{.4454} & \underline{.3028} & \underline{.0132} & \underline{.9967} & \underline{.0120} \\
\bottomrule
\end{tabular}
\end{table}

\subsection{Multi-Domain Capability Integration}\label{subsec:main_results}
We first evaluate multi-domain capability integration across three model families on the balanced mixture (Tab.~\ref{tab:main_results}), before testing the exact-pool objective on Qwen2.5 in Section~\ref{subsec:estimator_results}.

\textbf{VISTA attains the strongest capability recovery on every family.}
Its $(R_{\mathrm{avg}},R_{\mathrm{worst}})$ reaches $(0.445,0.303)$ on Qwen2.5, $(0.390,0.192)$ on Qwen2, and $(0.519,0.476)$ on Gemma 2, ranking first on both measures within each family. ExOPD is consistently second, at $(0.388,0.291)$, $(0.329,0.163)$, and $(0.423,0.381)$, respectively. Relative to Hard MOPD, VISTA improves $R_{\mathrm{avg}}$ by $0.109$ on Qwen2.5, $0.070$ on Qwen2, and $0.140$ on Gemma 2, and improves $R_{\mathrm{worst}}$ by $0.089$, $0.053$, and $0.162$, respectively.

\textbf{The recovery gains do not trade one domain for another.}
VISTA also attains the highest raw score in all three domains on all three families: Raw IF/Math/Code of $58.4/49.4/59.6$ on Qwen2.5, $55.7/46.0/48.7$ on Qwen2, and $64.9/42.2/44.8$ on Gemma 2. Its raw-score improvements over Hard MOPD are positive in all nine family--domain pairs, ranging from $+1.7$ (Code on Qwen2) to $+4.9$ (Math on Gemma 2). In contrast, ExOPD's Math and Code gains over Hard MOPD on Qwen2 and Gemma 2 come with a Raw IF regression ($50.2$ versus $53.4$ and $58.6$ versus $62.8$), indicating that reward extrapolation reallocates capability across domains rather than integrating it. Even though ExOPD edges out VISTA on Qwen2 GSM8K ($61.2$ vs.\ $60.8$), VISTA improves all three domain-level raw scores simultaneously.

\textbf{The method ordering is stable across families.}
The recovery ordering VISTA $\succ$ ExOPD $\succ$ Hard MOPD holds on all three families for both $R_{\mathrm{avg}}$ and $R_{\mathrm{worst}}$. Single-teacher OPD trails all routed methods ($R_{\mathrm{avg}}$ of $0.214$, $0.224$, and $0.243$), showing that one generalist teacher provides insufficient domain-specific supervision, while SFT is the normalization origin by construction. Only the remaining positions vary: TA-OPD exceeds single-teacher OPD on every family but overtakes Hard MOPD only on Gemma 2, so token-level selection interacts with family characteristics rather than changing the overall picture. Moreover, VISTA surpasses ExOPD on both recovery metrics for every paired seed in all three families (Appendix~\ref{app:seed_results}).

\subsection{Exact-Pool Approximation and Estimator Fidelity}\label{subsec:estimator_results}
We next test the exact-pool premise directly against hard routing on Qwen2.5 and ask whether VISTA follows the Exact-Pool detached direction more accurately than the comparison estimators, and whether its two components, the routed-teacher control variate and the history-adaptive proposal, are necessary. Tab.~\ref{tab:estimator_analysis} reports final-checkpoint recovery together with gradient fidelity at the 100\% training probe on Qwen2.5.

\textbf{Exact Pool validates the premise, and VISTA tracks it closely.}
Exact Pool improves over Hard MOPD from $0.3358$ to $0.4576$ in $R_{\mathrm{avg}}$ and from $0.2144$ to $0.3157$ in $R_{\mathrm{worst}}$, confirming on Qwen2.5 the integration benefit observed in the multi-family study. VISTA attains $0.4454$ and $0.3028$, recovering most of the exact objective's advantage, and VISTA-U follows at $0.4256$ and $0.2872$. Random Teacher ($0.3607$, $0.2494$) and Plain IS ($0.3743$, $0.2550$) improve only marginally over Hard MOPD, so downstream recovery mirrors estimator fidelity rather than the objective alone.

\textbf{The routed control variate drives fidelity.}
At the final probe, Plain IS exhibits the worst relative gradient MSE ($0.3760$), since scaling absolute log-scores amplifies rare teacher draws; Random Teacher improves to $0.1310$ but still estimates the complete score from one randomly selected model. VISTA-U, which randomizes only the residual correction around the always-observed routed score, reduces RelMSE to $0.0308$; the gradient-cosine ordering is Exact Pool ($1.0000$) $\succ$ VISTA ($0.9967$) $\succ$ VISTA-U ($0.9887$) $\succ$ Hard MOPD ($0.9819$) $\succ$ Random Teacher ($0.9569$) $\succ$ Plain IS ($0.8316$).

\textbf{The adaptive proposal further reduces variance.}
At the same auxiliary-query probability, VISTA lowers RelMSE from $0.0308$ (VISTA-U) to $0.0132$ and raises cosine from $0.9887$ to $0.9967$, showing that residual-adaptive allocation preferentially queries the teachers that dominate the counterfactual correction. All stochastic estimators keep empirical relative bias below $0.05$ (VISTA $0.0120$, VISTA-U $0.0125$, Random Teacher $0.0307$, and Plain IS $0.0496$), consistent with their conditional unbiasedness; the $0.2673$ entry for Hard MOPD is instead its relative directional deviation from Exact Pool, not estimator bias. Probes in Appendix~\ref{app:checkpoint_fidelity} confirm lower RelMSE for VISTA than VISTA-U at all five checkpoints and every seed. Together, the two ablations show that both the control variate and the adaptive proposal contribute to VISTA's fidelity.

\subsection{Query Efficiency and Robustness}\label{subsec:efficiency_robustness}
The final three studies ask whether the Exact-Pool advantage persists under a restricted query budget, a varying query probability, and imbalanced domain mixtures.

\textbf{Performance versus Normalized Query Cost.}
Fig.~\ref{fig:efficiency_robustness}(a) places each method by its observed query cost and final recovery. Exact Pool obtains $R_{\mathrm{avg}}{=}0.4576$ at Normalized Query Cost $3.0000$, whereas VISTA reaches $0.4454$ at $1.5021$, closely approaching the exact objective at about half of its teacher evaluations. At a comparable cost of $1.5026$, VISTA-U reaches $0.4256$, so the adaptive proposal buys an additional $0.0198$ of recovery without increasing the observed query cost. Over three epochs on four A100-80GB GPUs (fixed teacher placement and microbatching, ${\sim}25$~GiB peak memory; Appendix~\ref{app:elapsed_cost}), training takes ${\sim}5.6$~h for Hard MOPD, ${\sim}6.3$~h for VISTA, and ${\sim}8.0$~h for Exact Pool: VISTA cuts wall-clock time by 21.3\% ($1.27\times$ speedup) versus Exact Pool while retaining 97.3\% of its $R_{\mathrm{avg}}$, and adds $+0.1096$ $R_{\mathrm{avg}}$ over Hard MOPD for $+0.7$~h on the same schedule.

\textbf{Sensitivity to the auxiliary-query probability.}
Across $p\in[0.10,1.00]$, $R_{\mathrm{avg}}$ rises monotonically from $0.2376$ to $0.4591$ and $R_{\mathrm{worst}}$ from $0.1362$ to $0.3194$ (Fig.~\ref{fig:efficiency_robustness}(b)), while RelMSE drops from $0.0786$ to $0.0055$ and cosine rises from $0.9447$ to $0.9989$ (Fig.~\ref{fig:efficiency_robustness}(c); Tab.~\ref{tab:seed_sweep}). Reflecting the $1/p$ variance scaling of Corollary~\ref{cor:convergence}, $p{=}0.10$ trails Hard MOPD ($0.3358$), whereas every $p{\geq}0.25$ surpasses Hard MOPD, RT, and Plain IS: $p{=}1.00$ peaks at two queries, and default $p{=}0.50$ retains 97.3\% of Exact-Pool $R_{\mathrm{avg}}$ at $1.5$ queries.

\textbf{Robustness under imbalanced domain mixtures.}
Fig.~\ref{fig:efficiency_robustness}(d) shows that Hard MOPD deteriorates sharply in the domains starved by the skew: its $R_{\mathrm{worst}}$ falls from $0.2144$ under the balanced mixture to $0.033$, $0.021$, and $0.128$ under the IF-, Math-, and Code-dominant mixtures, with Raw Math dropping from $46.7$ to $42.6$ under the first and Raw IF from $56.0$ to $49.1$ under the second. Counterfactual supervision prevents this collapse: Exact Pool preserves $R_{\mathrm{worst}}$ of $0.244$, $0.274$, and $0.258$, and VISTA remains close behind at $0.223$, $0.236$, and $0.246$, with raw scores within $0.6$ points of Exact Pool in every domain and mixture. The same ordering already holds under the balanced mixture (VISTA $0.303$, Exact Pool $0.316$, Hard MOPD $0.214$), so the advantage of counterfactual supervision is amplified by imbalance rather than created by it. The Math-dominant skew produces the largest worst-domain degradation overall and the IF-dominant skew is VISTA's most challenging setting (Tab.~\ref{tab:app_imbalance_results}).

\section{Conclusion}\label{sec:conclusion}
We presented VISTA, a routing-preserving importance-sampling framework for multi-teacher on-policy distillation. Using the always-queried routed specialist as a control variate and historical residuals to guide sparse auxiliary queries, VISTA yields a conditionally unbiased estimator of the detached exact-pool update in $1+p$ expected teacher queries per rollout while bounding route-direction discrepancy. With three specialists ($p{=}0.5$), VISTA improves average and worst-domain recovery over hard routing and OPD baselines across three model families; on Qwen2.5, it retains $97.3\%$ of Exact-Pool $R_{\mathrm{avg}}$ with half the teacher queries and $21.3\%$ lower training time, remains effective across $p\in[0.25,1]$ and skewed mixtures, and scales to full-parameter 7B$\to$1.5B ($R_{\mathrm{avg}}$ $0.4894$ vs.\ $0.3431$ Hard MOPD, $0.5006$ Exact Pool) and 14B$\to$7B distillation ($0.7541$ vs.\ $0.6784$ and $0.7936$; Appendix~\ref{app:student_scale}).
While the $1+p$ query expectation and uniform-weight coefficient ceiling $\rho/(p\epsilon_q)$ hold for any $K$, warm-up coverage and serving costs depend on $K$, and our experiments use three same-family specialists with domain-label routing; scaling to larger pools, conflicting teachers, and learned routers remains a promising future direction (Appendix~\ref{app:limitations}).
\section*{Acknowledgments}
This work received no external or third-party funding over the past 36 months and was conducted independently by the authors without dedicated grant support.

\bibliographystyle{unsrt}
\bibliography{template}

\clearpage
\appendix

\section{Complete VISTA Algorithm}\label{app:algorithm}

This appendix provides a self-contained implementation specification of VISTA: the exact inputs and initialization, the full batched training loop, the batching semantics that determine correctness, and the distributed systems design. Notation follows the main text.

\subsection{Inputs and Initialization}\label{app:inputs}
VISTA requires the following inputs:
\begin{itemize}
    \item \textbf{Prompt mixture:} datasets $\{\mathcal{D}_d\}_{d=1}^M$ with domain prior $p_{\mathcal{M}}$.
    \item \textbf{Teacher pool:} $\mathcal{P}=\{\pi_1,\dots,\pi_K\}$, frozen for the duration of distillation.
    \item \textbf{Student:} initial policy $\pi_{\theta_0}$ and an optimizer $\mathcal{O}$ with learning rate $\eta$.
    \item \textbf{Routing function:} a domain-level router $r:\mathcal{M}\rightarrow\{1,\dots,K\}$. For prompt-level routing, the domain-indexed statistics and proposals below are replaced by their prompt-indexed counterparts.
    \item \textbf{Pool weights:} $\beta$ determined by a single global counterfactual mass $\rho$ and an auxiliary allocation $\nu_{d,j}$ (uniform, $\nu_{d,j}=1/(K-1)$, unless stated otherwise).
    \item \textbf{Query schedule:} auxiliary-query probability $p\in(0,1]$.
    \item \textbf{Proposal statistics:} EMA coefficient $\gamma\in(0,1)$, exploration floor $\epsilon_q\in(0,1)$, residual offset $\delta>0$, initial residual value $v_0>0$.
    \item \textbf{Schedule parameters:} warm-up length $N_{\mathrm{warm}}$, proposal refresh interval $I_q$, batch size $B$, iteration count $N$, and an optional diagnostic probe interval $I_{\mathrm{probe}}$.
\end{itemize}
The residual table is initialized as $V_{d,j}^{(0)}=v_0$ for every domain--teacher pair with $j\neq r(d)$, and the initial proposal $q_d^{(0)}$ is uniform over the $K-1$ non-routed teachers. Uniform sampling during warm-up ($n\leq N_{\mathrm{warm}}$) is the cold-start phase of VISTA; subsequent draws use the history-adaptive proposal.

\paragraph{Tag-free and hybrid prompts.} When domain labels are unavailable, a prompt-level router selects $r_x=\arg\max_j\widehat P(j\mid x)$ prior to any teacher evaluation, optionally falling back to a generalist teacher on low-confidence or cross-domain inputs. Because $r_x$, the induced weights $\beta_{x,j}$, and any full-support proposal $q_x$ are fixed before drawing the auxiliary teacher, Theorem~\ref{thm:unbiased} continues to guarantee exact conditional unbiasedness with respect to the router-induced pool objective (whereas misrouting shifts that target pool itself rather than introducing estimator bias). All experiments in this paper use the dataset domain labels.

\subsection{Full Training Pseudocode}\label{app:pseudocode}
Algorithm~\ref{alg:vista_full} states the complete batched training loop. The compact per-iteration view appears as Algorithm~1 of the main text; here we make batching, masking, importance correction, stop-gradient placement, residual updates, proposal refresh, and checkpointing explicit.

\begin{algorithm}[t]
\small
\caption{VISTA: full training procedure}\label{alg:vista_full}
\textbf{Input:} $\{\mathcal{D}_d\}_{d=1}^M$, $p_{\mathcal{M}}$, $\mathcal{P}$, $\pi_{\theta_0}$, $r$, $\beta$ (global $\rho$, allocation $\nu$), $p$, $\gamma$, $\epsilon_q$, $\delta$, $v_0$, $N_{\mathrm{warm}}$, $I_q$, optional $I_{\mathrm{probe}}$, $B$, $N$, optimizer $\mathcal{O}$ with rate $\eta$\\
\textbf{Output:} distilled student $\pi_{\theta_N}$
\begin{algorithmic}[1]
\STATE Initialize $V_{d,j}^{(0)}\gets v_0$ for all $d$ and $j\neq r(d)$; set $q_d^{(0)}\gets\mathrm{Uniform}(\{j:j\neq r(d)\})$ for all $d$
\FOR{$n=1$ \TO $N$}
    \STATE Sample a batch $\{(d_i,x_i)\}_{i=1}^{B}$ with $d_i\sim p_{\mathcal{M}}$, $x_i\sim\mathcal{D}_{d_i}$; set $r_{x_i}=r(d_i)$
    \STATE Set the draw proposal $\bar q_d^{(n)}\gets\mathrm{Uniform}(\{j:j\neq r(d)\})$ if $n\leq N_{\mathrm{warm}}$, and $\bar q_d^{(n)}\gets q_d^{(n-1)}$ otherwise
    \STATE Generate rollouts $y_i\sim\pi_{\theta_{n-1}}(\cdot\mid x_i)$ with states $s_{i,t}=(x_i,y_{i,<t})$ and lengths $T_i$
    \STATE Evaluate student log-probabilities $\log\pi_{\theta_{n-1}}(y_{i,t}\mid s_{i,t})$ and routed-teacher log-scores $\ell^{(i)}_{r_{x_i},t}=\log\pi_{r_{x_i}}(y_{i,t}\mid s_{i,t})$ on all valid tokens
    \FOR{$i=1$ \TO $B$}
        \STATE Draw $Z_i\sim\mathrm{Bernoulli}(p)$; \textbf{if} $Z_i=1$ \textbf{then} sample $J_i\sim\bar q_{d_i}^{(n)}$ over $J_i\neq r_{x_i}$
    \ENDFOR
    \STATE Group auxiliary requests by teacher ID and evaluate $\ell^{(i)}_{J_i,t}=\log\pi_{J_i}(y_{i,t}\mid s_{i,t})$ for every $i$ with $Z_i=1$
    \FOR{$i=1$ \TO $B$}
        \IF{$Z_i=1$}
            \STATE Compute residual $\Delta^{(i)}_{J_i,t}=\ell^{(i)}_{J_i,t}-\ell^{(i)}_{r_{x_i},t}$ and importance weight $w_i=\beta_{x_i,J_i}/\bar q_{d_i}^{(n)}(J_i)$
            \STATE $\widehat m_{i,t}\gets \ell^{(i)}_{r_{x_i},t}+\dfrac{1}{p}\,w_i\,\Delta^{(i)}_{J_i,t}$ for all valid $t$
        \ELSE
            \STATE $\widehat m_{i,t}\gets \ell^{(i)}_{r_{x_i},t}$ for all valid $t$
        \ENDIF
        \STATE $\widehat A_{i,t}\gets \widehat m_{i,t}-\log\pi_{\theta_{n-1}}(y_{i,t}\mid s_{i,t})$ for all valid $t$
    \ENDFOR
    \STATE $\widehat{\mathcal{L}}_{\mathrm{VISTA}}\gets -\dfrac{1}{B}\sum_{i=1}^{B}\dfrac{1}{T_i}\sum_{t=1}^{T_i}\sg\bigl[\widehat A_{i,t}\bigr]\log\pi_\theta(y_{i,t}\mid s_{i,t})$ over unmasked tokens
    \STATE Update student: $\theta_n\gets\mathcal{O}\bigl(\theta_{n-1},\nabla_\theta\widehat{\mathcal{L}}_{\mathrm{VISTA}}\bigr)$
    \STATE Carry forward $V^{(n)}\gets V^{(n-1)}$ and $q^{(n)}\gets q^{(n-1)}$
    \FOR{each queried pair $(d,j)$ with $\mathcal I_{d,j}^{(n)}=\{i:d_i=d,\ Z_i=1,\ J_i=j\}\neq\varnothing$}
        \STATE $R_{d,j}^{(n)}\gets\dfrac{1}{|\mathcal I_{d,j}^{(n)}|}\sum_{i\in\mathcal I_{d,j}^{(n)}}\dfrac{1}{T_i}\sum_{t=1}^{T_i}\bigl(\Delta^{(i)}_{j,t}\bigr)^2$
        \STATE $V_{d,j}^{(n)}\gets\gamma\,V_{d,j}^{(n-1)}+(1-\gamma)R_{d,j}^{(n)}$
    \ENDFOR
    \IF{$n\bmod I_q=0$}
        \STATE Rebuild $\widetilde q_d(j)\propto\beta_{d,j}\bigl(\sqrt{V_{d,j}^{(n)}}+\delta\bigr)$ and set $q_d^{(n)}(j)\gets(1-\epsilon_q)\widetilde q_d(j)+\epsilon_q/(K-1)$ for all $d$; rebuild alias tables
    \ENDIF
    \IF{$I_{\mathrm{probe}}$ is enabled and $n\bmod I_{\mathrm{probe}}=0$}
        \STATE Evaluate the exact teacher pool on a held-out probe batch and log estimator diagnostics without updating $V$ or $q$
    \ENDIF
    \STATE Periodically checkpoint $\theta_n$, $\{V_{d,j}\}$, $\{q_d\}$, and the optimizer state for resumption
\ENDFOR
\end{algorithmic}
\end{algorithm}

\subsection{Batching Semantics}\label{app:batching}
The following conventions determine correctness and must be preserved by any implementation:
\begin{itemize}
    \item \textbf{Bernoulli granularity.} $Z_i$ is sampled \emph{per sequence}, not per token and not per batch. A single auxiliary decision governs every token of sequence $i$, so the correction remains a per-trajectory estimator and the expected auxiliary-query count is $p$ per rollout.
    \item \textbf{Auxiliary-teacher granularity.} Exactly one auxiliary teacher $J_i$ supervises all tokens of sequence $i$; teacher indices are never mixed within a trajectory.
    \item \textbf{Request grouping.} Teacher evaluations are grouped by teacher ID across the batch, so each distinct teacher receives at most one batched inference request per iteration.
    \item \textbf{Masking.} Residuals and losses are averaged over valid response tokens only; padding and prompt tokens are masked out of $\widehat{\mathcal{L}}_{\mathrm{VISTA}}$, of the EMA residual update, and of the $1/T_i$ normalization.
    \item \textbf{Batched EMA updates.} If several sequences query the same domain--teacher pair, their trajectory-level squared residuals are averaged before one EMA update. This removes order dependence within a batch.
    \item \textbf{Stop-gradient placement.} The operator $\sg[\cdot]$ is applied to the full advantage $\widehat A_{i,t}$ before it multiplies $\log\pi_\theta$; no gradient flows through teacher scores, the importance weight, or the proposal.
    \item \textbf{Importance-weight clipping.} VISTA uses the unclipped factor $w_i/p$. Clipping may improve numerical stability, but it breaks exact unbiasedness (Theorem~1 of the main text) and therefore defines a separate practical variant.
\end{itemize}

\subsection{Distributed Systems Implementation}\label{app:systems}
\textbf{Rollout workers.} Student trajectories are generated by dedicated rollout workers (e.g., a vLLM-style continuous-batching engine) and streamed to the training workers together with student log-probabilities.

\textbf{Teacher services.} Each teacher model runs as an inference service that can receive routed or auxiliary requests. Routed-teacher requests are issued for every sequence; auxiliary requests are issued only for sequences with $Z_i=1$ and are grouped by teacher ID.

\textbf{Prefix caching and overlap.} Within each teacher service, repeated prefixes may use model-specific prefix or KV caching when the serving runtime permits; cache states are not shared across different teacher models. Asynchronous scheduling may overlap teacher serving with student-side work without changing the estimator.

\textbf{Failure and timeout behavior.} A failed auxiliary request after $Z_i=1$ must not be silently treated as $Z_i=0$: doing so changes the effective query probability and generally biases the estimator, even when failure is independent of response content. The system should retry the request or resample from a fully specified proposal over available teachers and recompute the importance weight under that proposal. If drops are permitted, their success probabilities must be included in the sampling law and importance weight. Content-dependent drops are disallowed.

\textbf{Stale teacher scores.} Teachers are frozen during distillation, so scores never go stale within a run. If a teacher service is versioned or updated online, all scores within an iteration must come from one pinned snapshot, and the snapshot ID is recorded in the checkpoint.

\subsection{Pool Size and Auxiliary Weights}\label{app:pool_size}
Under uniform auxiliary weights $\beta_{x,j}=\rho/(K-1)$, the exploration floor in Eq.~\eqref{eq:floor} ensures $q_x(j)\geq\epsilon_q/(K-1)$ and therefore yields $K$-independent importance-weight and Bernoulli-coefficient ceilings:
{
\begin{equation}
w_j=\frac{\beta_{x,j}}{q_x(j)}\leq\frac{\rho}{\epsilon_q},
\qquad
\frac{w_j}{p}\leq\frac{\rho}{p\epsilon_q}.
\end{equation}
}
At the default hyperparameters ($\rho{=}0.2$, $p{=}0.5$, $\epsilon_q{=}0.1$), these ceilings remain $2$ and $4$ for any pool size $K$, preventing weight explosion from pool scaling alone. By contrast, proposal state and cold-start coverage scale explicitly with $K$: the table stores $M(K-1)$ residual entries, a balanced batch of $B$ rollouts yields $Bp/[M(K-1)]$ expected warm-up observations per domain--auxiliary pair, and querying every auxiliary teacher at least once within a single domain requires $(K-1)H_{K-1}/p$ expected rollouts under uniform warm-up, where $H_n=\sum_{i=1}^n 1/i$.

\begin{table}[t]
\centering
\small
\caption{Analytical cold-start scaling for $M=3$, $B=128$, $p=0.5$, and 70 uniform warm-up steps. Coverage gives expected single-domain rollouts to query every auxiliary teacher once.}
\label{tab:pool_scale}
\begin{tabular}{rrrrr}
\toprule
& Residual & \multicolumn{2}{c}{Observations per pair} & Coverage \\
$K$ & entries & per step & in warm-up & (rollouts) \\
\midrule
3  & 6  & 10.67 & 747 & 6.0 \\
8  & 21 &  3.05 & 213 & 36.3 \\
16 & 45 &  1.42 & 100 & 99.5 \\
\bottomrule
\end{tabular}
\end{table}

Tab.~\ref{tab:pool_scale} summarizes these analytical cold-start expectations across $K\in\{3,8,16\}$. While 70 warm-up steps still provide ${\sim}100$ expected observations per pair at $K=16$, per-pair refresh frequency declines with $K$ and practical throughput also depends on teacher residency and request dispatch; downstream recovery, gradient RelMSE, and wall-clock throughput for $K>3$ require direct empirical measurement.

In our experiments, $\rho=0.20$ retains an 80\% routed-specialist anchor and uniform $\nu_{d,j}=1/(K-1)$ avoids teacher-specific weight tuning. For fixed residuals, $\nu$, $p$, and $q$, the correction second moment in Eq.~\eqref{eq:second_moment} scales as $\rho^2/p$; raising $\rho$ from $0.2$ to $0.5$ therefore scales this second moment by $6.25\times$ and raises the ceiling on $w_j/p$ from $4$ to $10$. Because $(\rho,\nu)$ also alters the target barycenter (Proposition~\ref{prop:barycenter})---unlike the domain-mixture study, which varies prompt proportions at fixed pool weights---isolating estimator error across $(\rho,\nu)$ requires comparing VISTA against a same-target Exact Pool reference.

\section{Detailed Theoretical Proofs}\label{app:proofs}

This appendix collects complete proofs of Propositions~1--2, Theorems~1--2, and Corollary~1 of the main text, together with the variance decomposition that positions VISTA relative to token-level variance-reduction methods.

\subsection{Preliminaries}\label{app:preliminaries}
Let $\mathcal{V}$ be the finite token vocabulary and $\Delta(\mathcal{V})$ the probability simplex over $\mathcal{V}$. For every state $s$, each teacher distribution is assumed to have positive support,
\begin{equation}\label{eq:app_support}
\pi_j(v\mid s)>0,\qquad \forall j\in\{1,\dots,K\},\ \forall v\in\mathcal{V},
\end{equation}
which holds for ordinary softmax language-model outputs and ensures that all logarithms and reverse KL divergences are finite. For each prompt $x$, the teacher weights satisfy $\beta_{x,j}\geq 0$ and $\sum_{j=1}^{K}\beta_{x,j}=1$; under the routing-preserving construction, $\beta_{x,r_x}=1-\rho$ and $\sum_{j\neq r_x}\beta_{x,j}=\rho$.

All proofs concern the detached token-level gradient used by VISTA and by standard sampled-token OPD implementations \cite{agarwal2024policy,gu2023minillm}: the sampled trajectory and every quantity inside $\sg[\cdot]$ are treated as fixed when differentiating the outer log-probability. Recall the definitions $\psi_t=\nabla_\theta\log\pi_\theta(y_t\mid s_t)$, $\ell_{j,t}=\log\pi_j(y_t\mid s_t)$, $m_{x,t}=\sum_{j}\beta_{x,j}\ell_{j,t}$, and the detached pool direction $g_{\mathrm{Pool}}(\theta)=-\mathbb{E}\bigl[\frac{1}{T}\sum_t\sg[m_{x,t}-\log\pi_\theta(y_t\mid s_t)]\psi_t\bigr]$.

\subsection{Proof of Proposition~1 (Reverse-KL Teacher-Pool Barycenter)}\label{app:proof_barycenter}
We restate the claim: under the positive-support assumption, for fixed $x$ and $s_t$ the unique minimizer of $\min_{q\in\Delta(\mathcal{V})}\sum_{j}\beta_{x,j}D_{\mathrm{KL}}(q\,\|\,\pi_j(\cdot\mid s_t))$ is $\pi_{\beta_x}(v\mid s_t)\propto\prod_{j}\pi_j(v\mid s_t)^{\beta_{x,j}}$.

\begin{proof}
Fix $x$ and $s_t$, and abbreviate $\pi_j(v)=\pi_j(v\mid s_t)$ and $\beta_j=\beta_{x,j}$. Define the unnormalized geometric pool $\widetilde\pi_\beta(v)=\prod_{j=1}^{K}\pi_j(v)^{\beta_j}$ and its normalizing constant $Z_\beta=\sum_{u\in\mathcal{V}}\widetilde\pi_\beta(u)$; positivity gives $Z_\beta>0$. Let $\pi_\beta(v)=\widetilde\pi_\beta(v)/Z_\beta$. For any $q\in\Delta(\mathcal{V})$,
{\small
\begin{align}
\sum_{j=1}^{K}\beta_j\,D_{\mathrm{KL}}(q\,\|\,\pi_j)
&=\sum_{j=1}^{K}\beta_j\sum_{v\in\mathcal{V}}q(v)\log\bigl(q(v)/\pi_j(v)\bigr)\nonumber\\
&=\sum_{v\in\mathcal{V}}q(v)\Big[\log q(v)-{\textstyle\sum_{j=1}^{K}}\beta_j\log\pi_j(v)\Big]\nonumber\\
&=\sum_{v\in\mathcal{V}}q(v)\log\frac{q(v)}{\widetilde\pi_\beta(v)}.\label{eq:app_barycenter_step1}
\end{align}
}
Substituting $\widetilde\pi_\beta(v)=Z_\beta\,\pi_\beta(v)$ into Eq.~\eqref{eq:app_barycenter_step1},
\begin{align}
\sum_{j=1}^{K}\beta_j\,D_{\mathrm{KL}}(q\,\|\,\pi_j)
&=\sum_{v\in\mathcal{V}}q(v)\log\frac{q(v)}{Z_\beta\,\pi_\beta(v)}\nonumber\\
&=D_{\mathrm{KL}}(q\,\|\,\pi_\beta)-\log Z_\beta.\label{eq:app_barycenter_decomp}
\end{align}
The second term of Eq.~\eqref{eq:app_barycenter_decomp} does not depend on $q$. Since KL divergence is non-negative and equals zero if and only if its two arguments coincide, $q=\pi_\beta$ is the unique minimizer.
\end{proof}

\paragraph{State-dependent normalization as a baseline.} From the barycenter form, $\log\pi_{\beta_x}(y_t\mid s_t)=m_{x,t}-\log Z_{\beta_x}(s_t)$. Conditioned on $s_t$, the normalization term is independent of the sampled token $y_t$, so
\begin{multline}
\mathbb{E}_{y_t\sim\pi_\theta(\cdot\mid s_t)}\bigl[\log Z_{\beta_x}(s_t)\,\psi_t\,\big|\,s_t\bigr] \\
=\log Z_{\beta_x}(s_t)\sum_{v\in\mathcal{V}}\pi_\theta(v\mid s_t)\nabla_\theta\log\pi_\theta(v\mid s_t) \\
=\log Z_{\beta_x}(s_t)\,\nabla_\theta{\textstyle\sum_{v\in\mathcal{V}}}\,\pi_\theta(v\mid s_t)=0.\label{eq:app_baseline}
\end{multline}
Hence omitting the geometric normalizer does not change the expected detached score-function gradient, which is why the main text works with the unnormalized pooled score $m_{x,t}$.

\subsection{Proof of Proposition~2 (Residual Bound on Route-Direction Discrepancy)}\label{app:proof_route}
\begin{proof}
Fix a domain $d$. With $\bar g_d=\sum_{j}\beta_{d,j}g_{d,j}$, where $\beta_{d,j}=\beta_{x,j}$ under domain-level routing, and $\sum_{j}\beta_{x,j}=1$,
\begin{align}
g_{d,r(d)}-\bar g_d
&=-\mathbb{E}\Bigg[\Bigg(\ell_{r_x,t}-\sum_{j=1}^{K}\beta_{x,j}\ell_{j,t}\Bigg)\psi_t\,\Bigg|\,d\Bigg]\nonumber\\
&=\mathbb{E}\bigl[\bigl(m_{x,t}-\ell_{r_x,t}\bigr)\psi_t\,\big|\,d\bigr]
=\mathbb{E}\bigl[c_{x,t}\,\psi_t\,\big|\,d\bigr],\label{eq:app_direction_diff}
\end{align}
where the last equality uses $m_{x,t}-\ell_{r_x,t}=\sum_{j\neq r_x}\beta_{x,j}(\ell_{j,t}-\ell_{r_x,t})=c_{x,t}$, since $\sum_{j\neq r_x}\beta_{x,j}=\rho$ and $\beta_{x,r_x}=1-\rho$. By Jensen's inequality applied to the convex map $z\mapsto\|z\|_2^2$,
\begin{align}\label{eq:app_jensen}
B_d=\bigl\|\mathbb{E}[c_{x,t}\psi_t\mid d]\bigr\|_2^2
&\leq\mathbb{E}\bigl[c_{x,t}^2\,\|\psi_t\|_2^2\,\big|\,d\bigr]\nonumber\\
&\leq G^2\,\mathbb{E}\bigl[c_{x,t}^2\,\big|\,d\bigr],
\end{align}
using $\|\psi_t\|_2\leq G$ almost surely. It remains to bound $c_{x,t}^2$. By the weighted Cauchy--Schwarz inequality,
\begin{align}
c_{x,t}^2
&=\Bigg(\sum_{j\neq r_x}\sqrt{\beta_{x,j}}\,\sqrt{\beta_{x,j}}\,\Delta_{x,j,t}\Bigg)^2\nonumber\\
&\leq\Bigg(\sum_{j\neq r_x}\beta_{x,j}\Bigg)\Bigg(\sum_{j\neq r_x}\beta_{x,j}\Delta_{x,j,t}^2\Bigg)\nonumber\\
&=\rho\sum_{j\neq r_x}\beta_{x,j}\Delta_{x,j,t}^2.\label{eq:app_cs}
\end{align}
Substituting Eq.~\eqref{eq:app_cs} into Eq.~\eqref{eq:app_jensen} and taking expectations yields the claimed bound.
\end{proof}

\subsection{Proof of Theorem~1 (Conditional Unbiasedness of Adaptive VISTA)}\label{app:proof_unbiased}
\begin{proof}
At iteration $n$, let $\mathcal{H}_n$ be the $\sigma$-algebra generated by (i) the previous training history $\mathcal{F}_{n-1}$; (ii) the current sampled domain and prompt; (iii) the current student-generated trajectory; (iv) the routed-teacher and student log-probabilities; and (v) the proposal $q_n$ constructed before the current auxiliary draw. Conditioned on $\mathcal{H}_n$, the frozen teachers make $\ell_{r_x,t}$ and $\{\ell_{j,t}\}$ deterministic functions of the fixed trajectory, while $\beta_{x,j}$ and $q_n(j)$ are also fixed. We may therefore couple the implementation with independent variables $Z_n$ and $J_n$ satisfying $\mathbb{P}(Z_n=1\mid\mathcal{H}_n)=p$ and $\mathbb{P}(J_n=j\mid\mathcal{H}_n)=q_n(j)$; when $Z_n=0$, the value of $J_n$ is conceptual and no auxiliary evaluation is performed.

Then
{\small
\begin{align}
&\mathbb{E}\Bigg[\frac{Z_n}{p}\,\frac{\beta_{x,J_n}}{q_n(J_n)}\bigl(\ell_{J_n,t}-\ell_{r_x,t}\bigr)\,\Bigg|\,\mathcal{H}_n\Bigg]\nonumber\\
&=\mathbb{E}\Bigg[\frac{Z_n}{p}\,\Bigg|\,\mathcal{H}_n\Bigg]\nonumber\\
&\quad\cdot\mathbb{E}\Bigg[\frac{\beta_{x,J_n}}{q_n(J_n)}\bigl(\ell_{J_n,t}-\ell_{r_x,t}\bigr)\,\Bigg|\,\mathcal{H}_n\Bigg]\nonumber\\
&=\sum_{j\neq r_x}q_n(j)\,\frac{\beta_{x,j}}{q_n(j)}\bigl(\ell_{j,t}-\ell_{r_x,t}\bigr)
=\sum_{j\neq r_x}\beta_{x,j}\bigl(\ell_{j,t}-\ell_{r_x,t}\bigr),\label{eq:app_correction_mean}
\end{align}
}
where the support condition $q_n(j)\geq q_{\min}>0$ for every $j\neq r_x$ with $\beta_{x,j}>0$ ensures every denominator is nonzero. Consequently,
\begin{align}
\mathbb{E}\bigl[\widehat m_{x,t}^{\mathrm{VISTA}}\,\big|\,\mathcal{H}_n\bigr]
&=\ell_{r_x,t}+\sum_{j\neq r_x}\beta_{x,j}\bigl(\ell_{j,t}-\ell_{r_x,t}\bigr)\nonumber\\
&=\Bigg(1-\sum_{j\neq r_x}\beta_{x,j}\Bigg)\ell_{r_x,t}+\sum_{j\neq r_x}\beta_{x,j}\ell_{j,t}\nonumber\\
&=\beta_{x,r_x}\ell_{r_x,t}+\sum_{j\neq r_x}\beta_{x,j}\ell_{j,t}=m_{x,t},\label{eq:app_score_unbiased}
\end{align}
which proves score-level conditional unbiasedness.

Define the stochastic VISTA gradient on the current rollout,
\begin{equation}\label{eq:app_vista_gradient}
\widehat g_n^{\mathrm{VISTA}}=-\frac{1}{T}\sum_{t=1}^{T}\sg\bigl[\widehat m_{x,t}^{\mathrm{VISTA}}-\log\pi_{\theta_n}(y_t\mid s_t)\bigr]\psi_t.
\end{equation}
Conditioned on $\mathcal{H}_n$, both $\psi_t$ and the student log-probability are fixed, so linearity of conditional expectation together with Eq.~\eqref{eq:app_score_unbiased} gives
\begin{equation}\label{eq:app_conditional_gradient}
\mathbb{E}\bigl[\widehat g_n^{\mathrm{VISTA}}\,\big|\,\mathcal{H}_n\bigr]
=-\frac{1}{T}\sum_{t=1}^{T}\sg\bigl[m_{x,t}-\log\pi_{\theta_n}(y_t\mid s_t)\bigr]\psi_t.
\end{equation}
Taking expectation over the current rollout and applying the tower property,
\begin{align}
\mathbb{E}\bigl[\widehat g_n^{\mathrm{VISTA}}\,\big|\,\mathcal{F}_{n-1}\bigr]
&=\mathbb{E}\Bigl[\mathbb{E}\bigl[\widehat g_n^{\mathrm{VISTA}}\,\big|\,\mathcal{H}_n\bigr]\,\Big|\,\mathcal{F}_{n-1}\Bigr]\nonumber\\
&=g_{\mathrm{Pool}}(\theta_n).\label{eq:app_tower}
\end{align}
\end{proof}

\paragraph{Why history adaptation is permissible.} VISTA's proposal $q_n$ depends on observations from previous iterations, including the residual table $\{V_{d,j}^{(n-1)}\}$, and may also depend on the current domain $d$ and routed-teacher identity $r_x$. More generally, the proof permits any such history-based rule provided that $q_n$ is fixed before drawing the current $J_n$ and retains support over every counterfactual teacher with positive target weight. VISTA's uniform warm-up and exploration floor $q_d^{(n)}(j)\geq\epsilon_q/(K-1)$ satisfy both requirements.

\subsection{Proof of Theorem~2 (Tokenwise Variance-Optimal Oracle Proposal)}\label{app:proof_proposal}
\begin{proof}
Fix $x$, $s_t$, and $y_t$, and abbreviate $\Delta_j=\Delta_{x,j,t}$, $\beta_j=\beta_{x,j}$. The stochastic correction is $\widehat c=\frac{Z}{p}\frac{\beta_J}{q(J)}\Delta_J$, with conditional second moment
\begin{align}
\mathbb{E}_{Z,J}\bigl[\widehat c^{\,2}\bigr]
&=\mathbb{E}_Z\Bigg[\frac{Z^2}{p^2}\Bigg]\,\mathbb{E}_J\Bigg[\frac{\beta_J^2\Delta_J^2}{q(J)^2}\Bigg]
=\frac{1}{p}\sum_{j\in\mathcal{S}_{x,t}}\frac{\beta_j^2\Delta_j^2}{q(j)},\label{eq:app_second_moment}
\end{align}
since $\mathbb{E}[Z^2]=p$. The factor $1/p$ does not depend on $q$, so it suffices to minimize
\begin{align}
\Phi(q)&=\sum_{j\in\mathcal{S}_{x,t}}\frac{\beta_j^2\Delta_j^2}{q(j)}\label{eq:app_proposal_objective}\\
\text{subject to}\quad&q(j)>0,\ \ {\textstyle\sum_{j\in\mathcal{S}_{x,t}}}q(j)=1.\nonumber
\end{align}
Let $a_j=\beta_j|\Delta_j|>0$. By the Cauchy--Schwarz inequality,
\begin{align}
\Bigg(\sum_{j\in\mathcal{S}_{x,t}}a_j\Bigg)^2
&=\Bigg(\sum_{j\in\mathcal{S}_{x,t}}\frac{a_j}{\sqrt{q(j)}}\sqrt{q(j)}\Bigg)^2\nonumber\\
&\leq\Bigg(\sum_{j\in\mathcal{S}_{x,t}}\frac{a_j^2}{q(j)}\Bigg)\Bigg(\sum_{j\in\mathcal{S}_{x,t}}q(j)\Bigg)
=\Phi(q).\label{eq:app_proposal_cs}
\end{align}
Equality in Eq.~\eqref{eq:app_proposal_cs} holds if and only if $a_j/\sqrt{q(j)}=\lambda\sqrt{q(j)}$ for some constant $\lambda>0$ and every $j$, i.e., $q(j)=a_j/\lambda$. Enforcing $\sum_j q(j)=1$ gives $\lambda=\sum_{k\in\mathcal{S}_{x,t}}a_k$, hence
\begin{equation}\label{eq:app_optimal_proposal}
q^*(j)=\frac{\beta_j|\Delta_j|}{\sum_{k\in\mathcal{S}_{x,t}}\beta_k|\Delta_k|}.
\end{equation}
\end{proof}

\paragraph{Zero-residual teachers.} If $\beta_j|\Delta_j|=0$, teacher $j$ contributes neither to the correction mean nor to its second moment for the current token, so the unconstrained optimum may assign it zero probability. VISTA nevertheless keeps a positive exploration floor: residuals are unknown before querying and evolve during training, and the floor trades a small increase in conditional variance for support preservation and adaptation to nonstationarity.

\paragraph{Vector-valued gradient correction.} For a fixed token, the gradient correction is $-\widehat c\,\psi_t$. Because $\psi_t$ is fixed when conditioning on $x$, $s_t$, and $y_t$,
\begin{equation}\label{eq:app_vector_moment}
\mathbb{E}\bigl[\bigl\|\widehat c\,\psi_t\bigr\|_2^2\bigr]=\|\psi_t\|_2^2\,\mathbb{E}\bigl[\widehat c^{\,2}\bigr],
\end{equation}
so the proposal minimizing the scalar score-correction second moment also minimizes the conditional second moment of the token-level gradient correction.

\paragraph{Sequence-level teacher draw and historical RMS proxy.} Because VISTA samples a single auxiliary teacher per trajectory, let $h_j=T^{-1}\sum_{t=1}^T\Delta_{x,j,t}\psi_t$ denote teacher $j$'s unweighted sequence-gradient residual on a fixed rollout. Minimizing the conditional second moment $p^{-1}\sum_{j\ne r_x}\beta_{x,j}^2\|h_j\|_2^2/q_x(j)$ via Cauchy--Schwarz yields the fixed-rollout sequence oracle $q_{\mathrm{seq}}^*(j)\propto\beta_{x,j}\|h_j\|_2$ over nonzero terms. Under $\|\psi_t\|_2\leq G$, the triangle and Cauchy--Schwarz inequalities give
{
\begin{equation}
\|h_j\|_2 \leq \frac{1}{T}\sum_{t=1}^T |\Delta_{x,j,t}|\,\|\psi_t\|_2
\leq G\sqrt{\frac{1}{T}\sum_{t=1}^T\Delta_{x,j,t}^2},
\end{equation}
}
motivating the trajectory RMS residual as a tractable upper-bound proxy that is conservative when token-level contributions cancel across positions. In practice, Eq.~\eqref{eq:ema_update} estimates this RMS statistic from historical domain-level observations rather than the unqueried current rollout; while historical aggregation does not capture prompt-specific heterogeneity or instantaneous student drift, Theorem~\ref{thm:unbiased} guarantees exact conditional unbiasedness for any resulting full-support proposal, and Section~\ref{app:checkpoint_fidelity} confirms consistent variance reduction throughout training.

\subsection{Variance Decomposition and the Role of \texorpdfstring{$p$}{p}}\label{app:variance}
The VISTA gradient estimator contains four sources of randomness: (i) domain, prompt, and rollout sampling; (ii) sampled-token randomness within each rollout; (iii) auxiliary teacher-index sampling $J_n\sim q_n$; and (iv) Bernoulli query thinning $Z_n\sim\mathrm{Bernoulli}(p)$. We decompose the total error around the exact pool direction $g_{\mathrm{Pool}}(\theta_n)$ by nested conditioning on $\mathcal{F}_{n-1}\subseteq\mathcal{H}_n$. Write
\begin{align}
&\widehat g_n^{\mathrm{VISTA}}-g_{\mathrm{Pool}}(\theta_n)\nonumber\\
&=\underbrace{\widehat g_n^{\mathrm{VISTA}}-\mathbb{E}\bigl[\widehat g_n^{\mathrm{VISTA}}\,\big|\,\mathcal{H}_n\bigr]}_{\text{teacher-index and Bernoulli noise}}\nonumber\\
&\quad+\underbrace{\mathbb{E}\bigl[\widehat g_n^{\mathrm{VISTA}}\,\big|\,\mathcal{H}_n\bigr]-g_{\mathrm{Pool}}(\theta_n)}_{\text{rollout and sampled-token noise}}.\label{eq:app_error_split}
\end{align}
The two terms are uncorrelated in expectation: the first has conditional mean zero given $\mathcal{H}_n$, while the second is $\mathcal{H}_n$-measurable. Hence
{\footnotesize
\begin{align}
\mathbb{E}\bigl\|\widehat g_n^{\mathrm{VISTA}}-g_{\mathrm{Pool}}(\theta_n)\bigr\|_2^2
&=\mathbb{E}\bigl\|\widehat g_n^{\mathrm{VISTA}}-\mathbb{E}[\widehat g_n^{\mathrm{VISTA}}\mid\mathcal{H}_n]\bigr\|_2^2\nonumber\\
&\quad+\mathbb{E}\bigl\|\mathbb{E}[\widehat g_n^{\mathrm{VISTA}}\mid\mathcal{H}_n]\nonumber\\
&\hspace{66pt}-g_{\mathrm{Pool}}(\theta_n)\bigr\|_2^2.\label{eq:app_total_variance}
\end{align}
}

\textbf{Teacher-sampling term.} By Eq.~\eqref{eq:app_conditional_gradient}, $\mathbb{E}[\widehat g_n^{\mathrm{VISTA}}\mid\mathcal{H}_n]$ is the \emph{exact-pool} detached gradient on the current rollout. The deviation of $\widehat g_n^{\mathrm{VISTA}}$ from it arises solely from $Z_n$ and $J_n$. Define the auxiliary correction before Bernoulli thinning,
\begin{equation}\label{eq:app_Hn}
H_n=-\frac{1}{T}\sum_{t=1}^{T}\frac{\beta_{x,J_n}}{q_n(J_n)}\,\Delta_{x,J_n,t}\,\psi_t,
\end{equation}
so that the applied correction is $\frac{Z_n}{p}H_n$. Since $Z_n^2=Z_n$, $\mathbb{E}[Z_n\mid\mathcal{H}_n]=p$, and $Z_n$ is conditionally independent of $J_n$ given $\mathcal{H}_n$,
\begin{align}
\mathbb{E}\Bigg[\Bigg\|\frac{Z_n}{p}H_n\Bigg\|_2^2\,\Bigg|\,\mathcal{H}_n\Bigg]
&=\frac{1}{p}\,\mathbb{E}\bigl[\|H_n\|_2^2\,\big|\,\mathcal{H}_n\bigr].\label{eq:app_p_second_moment}
\end{align}
Because variance is bounded by the second moment, if $\mathbb{E}[\|H_n\|_2^2\mid\mathcal{H}_n]\leq\sigma_{\mathrm{T}}^2$ uniformly over histories, the conditional teacher-sampling variance is at most $\sigma_{\mathrm{T}}^2/p$. This is the $1/p$ dependence used in Corollary~1: reducing $p$ decreases the expected number of teacher evaluations but amplifies the variance of the surviving corrections.

\textbf{Rollout term.} The second term of Eq.~\eqref{eq:app_total_variance} is the deviation of the exact-pool detached gradient on one rollout from its expectation $g_{\mathrm{Pool}}(\theta_n)$; it aggregates domain/prompt sampling and the sampled-token randomness of the score-function estimator, and we denote its bound by $\sigma_{\mathrm{R}}^2$. This term is present in \emph{every} sampled-token OPD estimator, including exact-pool training itself; it is not introduced by VISTA.

\textbf{Orthogonality with token-level variance reduction.} The decomposition explains why VISTA and token-level control-variate methods such as vOPD \cite{song2026survey} are orthogonal: vOPD attaches a detached value baseline to the score-function term $\psi_t$, reducing the sampled-token (action) variance inside the rollout term, while VISTA attaches the routed-teacher score as a control variate to the teacher index, reducing the first term of Eq.~\eqref{eq:app_total_variance}. The two random variables are distinct, so the baselines compose without interference: a combined estimator subtracts both the token-level baseline and the routed-teacher baseline and remains unbiased by the same conditional argument as Theorem~1. Altogether,
\begin{equation}\label{eq:app_variance_bound}
\mathbb{E}\Bigl[\bigl\|\widehat g_n^{\mathrm{VISTA}}-g_{\mathrm{Pool}}(\theta_n)\bigr\|_2^2\,\Big|\,\mathcal{F}_{n-1}\Bigr]
\leq\sigma_{\mathrm{R}}^2+\frac{\sigma_{\mathrm{T}}^2}{p},
\end{equation}
which is the variance assumption used below.

\subsection{Proof of Corollary~1 (Stochastic Convergence)}\label{app:proof_convergence}
We first state the assumptions precisely:
\begin{enumerate}
    \item \textbf{Smooth objective.} $g_{\mathrm{Pool}}(\theta)=\nabla F(\theta)$ for an $L$-smooth $F$: $F(\theta')\leq F(\theta)+\langle\nabla F(\theta),\theta'-\theta\rangle+\frac{L}{2}\|\theta'-\theta\|_2^2$.
    \item \textbf{Bounded below.} $F(\theta)\geq F_\star$ for all $\theta$.
    \item \textbf{Conditionally unbiased estimator.} $\mathbb{E}[\widehat g_n^{\mathrm{VISTA}}\mid\mathcal{F}_{n-1}]=\nabla F(\theta_n)$, established by Theorem~1.
    \item \textbf{Bounded conditional variance.} Eq.~\eqref{eq:app_variance_bound} holds with finite $\sigma_{\mathrm{R}}^2$ and $\sigma_{\mathrm{T}}^2$.
    \item \textbf{Positive proposal support.} $q_n(j)\geq q_{\min}>0$ for every $j\neq r_x$ with $\beta_{x,j}>0$, as guaranteed by the exploration floor.
\end{enumerate}
Teacher log-probability ratios are not bounded a priori, so bounded conditional variance is an explicit analytical assumption rather than a consequence of finite vocabulary. In practice, the proposal floor and importance-weight diagnostics help detect violations. The corollary applies to the unclipped estimator: clipping importance weights, advantages, or gradients changes the estimator or update and requires a separate analysis.

\begin{proof}
Write $F_n=F(\theta_n)$, $\nabla F_n=\nabla F(\theta_n)$, and $\widehat g_n=\widehat g_n^{\mathrm{VISTA}}$. By $L$-smoothness and the update $\theta_{n+1}=\theta_n-\eta\widehat g_n$,
\begin{equation}\label{eq:app_smooth_descent}
F_{n+1}\leq F_n-\eta\langle\nabla F_n,\widehat g_n\rangle+\frac{L\eta^2}{2}\|\widehat g_n\|_2^2.
\end{equation}
Taking conditional expectation given $\mathcal{F}_{n-1}$ and using conditional unbiasedness,
\begin{align}
\mathbb{E}\bigl[F_{n+1}\,\big|\,\mathcal{F}_{n-1}\bigr]
&\leq F_n-\eta\|\nabla F_n\|_2^2\nonumber\\
&\quad+\frac{L\eta^2}{2}\,\mathbb{E}\bigl[\|\widehat g_n\|_2^2\,\big|\,\mathcal{F}_{n-1}\bigr].\label{eq:app_conditional_descent}
\end{align}
The conditional second moment decomposes as
\begin{align}
\mathbb{E}\bigl[\|\widehat g_n\|_2^2\,\big|\,\mathcal{F}_{n-1}\bigr]
&=\|\nabla F_n\|_2^2+\mathbb{E}\bigl[\|\widehat g_n-\nabla F_n\|_2^2\,\big|\,\mathcal{F}_{n-1}\bigr]\nonumber\\
&\leq\|\nabla F_n\|_2^2+\sigma_{\mathrm{R}}^2+\frac{\sigma_{\mathrm{T}}^2}{p}.\label{eq:app_second_decomp}
\end{align}
Substituting Eq.~\eqref{eq:app_second_decomp} into Eq.~\eqref{eq:app_conditional_descent},
\begin{align}
\mathbb{E}\bigl[F_{n+1}\,\big|\,\mathcal{F}_{n-1}\bigr]
&\leq F_n-\Bigg(\eta-\frac{L\eta^2}{2}\Bigg)\|\nabla F_n\|_2^2\nonumber\\
&\quad+\frac{L\eta^2}{2}\Bigg(\sigma_{\mathrm{R}}^2+\frac{\sigma_{\mathrm{T}}^2}{p}\Bigg).\label{eq:app_descent_variance}
\end{align}
For $\eta\leq 1/L$, $\eta-\frac{L\eta^2}{2}\geq\frac{\eta}{2}$. Taking total expectation and rearranging,
\begin{equation}\label{eq:app_telescope_step}
\frac{\eta}{2}\,\mathbb{E}\bigl\|\nabla F_n\bigr\|_2^2
\leq
\mathbb{E}[F_n]-\mathbb{E}[F_{n+1}]
+\frac{L\eta^2}{2}\Bigg(\sigma_{\mathrm{R}}^2+\frac{\sigma_{\mathrm{T}}^2}{p}\Bigg).
\end{equation}
Summing Eq.~\eqref{eq:app_telescope_step} from $n=0$ to $N-1$ and using $F(\theta_N)\geq F_\star$,
\begin{align}
\frac{\eta}{2}\sum_{n=0}^{N-1}\mathbb{E}\bigl\|\nabla F_n\bigr\|_2^2
&\leq F(\theta_0)-F_\star+\frac{L\eta^2 N}{2}\Bigg(\sigma_{\mathrm{R}}^2+\frac{\sigma_{\mathrm{T}}^2}{p}\Bigg).\label{eq:app_summed}
\end{align}
Dividing by $\eta N/2$ gives the claimed bound.
\end{proof}

\paragraph{Interpretation.} For fixed $p$, choosing a step size that is constant within each run and scales as $\eta=\Theta(N^{-1/2})$ yields an $O(N^{-1/2})$ bound on the average squared gradient norm. For fixed $\eta$, the bound approaches a neighborhood controlled by $L\eta(\sigma_{\mathrm{R}}^2+\sigma_{\mathrm{T}}^2/p)$; the corollary does not assert convergence of individual iterates. Increasing $p$ reduces the teacher-sampling term but raises expected teacher cost. VISTA's adaptive proposal aims to shrink the constant $\sigma_{\mathrm{T}}^2$ by assigning probability mass to teachers with larger residual contributions; it does not remove the fundamental $1/p$ dependence introduced by Bernoulli thinning.

\section{Experimental Configuration}\label{app:experiments}

\subsection{Base Models}\label{app:base_models}
\textbf{Qwen2.5 family.} The Qwen2.5 series \cite{qwen2025qwen25technicalreport} extends the Qwen2 architecture with expanded pre-training corpora (18 trillion tokens), enhanced data-filtering pipelines, and a refined tokenizer design. We employ Qwen2.5-7B (\texttt{Qwen/Qwen2.5-7B}) as the teacher and Qwen2.5-1.5B (\texttt{Qwen/Qwen2.5-1.5B}) as the student, utilizing parameter counts and architectural dimensions identical to their Qwen2 counterparts to ensure structural consistency across evaluations.

\textbf{Qwen2 family.} The Qwen2 series \cite{yang2024qwen2technicalreport} employs SwiGLU activation functions, grouped-query attention, and Dual-Chunk Attention with YARN positional encoding, and is pre-trained on multilingual corpora spanning code, mathematics, and general text. We use Qwen2-7B (\texttt{Qwen/Qwen2-7B}; 7.62B parameters, 28 layers, 28 attention heads, hidden size 3584) as the teacher and Qwen2-1.5B (\texttt{Qwen/Qwen2-1.5B}; 1.54B parameters, 28 layers, 12 attention heads, hidden size 1536) as the student, matching the official model configurations.

\textbf{Gemma 2 family.} Gemma 2 \cite{team2024gemma} introduces an interleaved attention mechanism that combines local sliding-window attention (window size 4096) with periodic global attention, balancing computational efficiency with long-range dependency modeling. We use Gemma-2-9B-it (\texttt{google/gemma-2-9b-it}; 9.24B parameters, 42 layers, 16 attention heads, hidden size 3584) as the teacher and Gemma-2-2B-it (\texttt{google/gemma-2-2b-it}; 2.61B parameters, 26 layers, 8 attention heads, hidden size 2304) as the student. The Qwen backbones are base (pre-training) checkpoints, and all backbones are further fine-tuned on the corresponding training mixtures as described below.

\subsection{Datasets}\label{app:datasets}
\textbf{Training data.} The balanced training corpus contains 60,000 prompts drawn from three curated sources:
\begin{itemize}
\item \textit{UltraChat200k} \cite{ding2023enhancing}: 20,000 instructional dialogue prompts spanning open-ended dialogue, knowledge-grounded question answering, summarization, and creative writing, used for instruction following (IF).
\item \textit{MetaMathQA} \cite{yu2023metamath}: 20,000 mathematical-reasoning prompts covering arithmetic, algebra, geometry, and multi-step word problems, constructed via answer augmentation and diverse-chain reasoning.
\item \textit{WizardCoder Code Evol-Instruct} \cite{luo2023wizardcoder,xu2024wizardlm}: 20,000 prompts from \texttt{nickrosh/Evol-Instruct-Code-80k-v1} spanning debugging, refactoring, and multi-language algorithmic problem solving, generated through evolutionary instruction refinement.
\end{itemize}
We fix these prompt IDs and assign each prompt exactly one label in $\{\mathrm{IF},\mathrm{Math},\mathrm{Code}\}$; the label determines the routed specialist teacher, and the same selected prompts are used by every method. The imbalance study changes only the prompt-presentation ratio: the balanced and IF-, Math-, and Code-dominant conditions use $20\mathrm{k}/20\mathrm{k}/20\mathrm{k}$, $48\mathrm{k}/6\mathrm{k}/6\mathrm{k}$, $6\mathrm{k}/48\mathrm{k}/6\mathrm{k}$, and $6\mathrm{k}/6\mathrm{k}/48\mathrm{k}$ presentations, respectively, sampling with replacement from the same fixed 20k domain subsets.

\textbf{Evaluation data.} Evaluation spans six benchmarks:
\begin{itemize}
\item \textit{Instruction following:} the general-domain WizardLM Evol-Instruct test set (\texttt{WizardLM\_testset.jsonl}, distinct from the code-training corpus above) \cite{xu2024wizardlm} and the UltraFeedback evaluation split \cite{cui2023ultrafeedback}, scored by Winning Rate under bidirectional pairwise LLM judging \cite{zheng2023judging}.
\item \textit{Mathematical reasoning:} the official test sets of GSM8K \cite{cobbe2021training} (1.3K grade-school arithmetic problems) and MATH \cite{hendrycks2021measuring} (5K competition-level problems), both disjoint from the MetaMathQA training split, scored by Pass@1.
\item \textit{Code generation:} HumanEval \cite{chen2021evaluating} (164 hand-written Python problems) and the original MBPP benchmark \cite{austin2021program} (500 test problems from the original split), scored by Pass@1 under the EvalPlus harness \cite{liu2023your}, which executes generations against both held-out and automatically mutated test cases.
\end{itemize}

\begin{table}[t]
\scriptsize
\centering
\setlength{\tabcolsep}{4.0pt}
\caption{Common training, rollout, and VISTA configuration. Experiment-specific overrides are stated in Section~\ref{app:experiment_protocols}.}
\label{tab:app_common_hparams}
\begin{tabular}{p{0.19\textwidth}p{0.27\textwidth}p{0.19\textwidth}p{0.27\textwidth}}
\toprule
\textbf{Configuration} & \textbf{Value} & \textbf{Configuration} & \textbf{Value} \\
\midrule
Adaptation & LoRA, rank 16, scaling 32, dropout 0.05 & LoRA targets & Q/K/V/O and gate/up/down projections \\
Optimizer & AdamW; $\beta_1{=}0.9$, $\beta_2{=}0.95$, $\epsilon{=}10^{-8}$ & Learning rate / schedule & $5{\times}10^{-5}$; cosine decay; 3\% warm-up \\
Weight decay / grad.\ clip & $0.0$ / $1.0$ & Precision / epochs & BF16 / 3 \\
Effective batch & 128 ($4$ GPUs $\times$ 4 sequences $\times$ 8 accumulation steps) & Training seeds & 42, 43, 44 \\
Student rollouts & One response per prompt presentation & Rollout sampling & Temperature 0.8; top-$p$ 0.95; no top-$k$ \\
Maximum response & 512 generated tokens & Token handling & Mask prompt/padding; normalize by valid response tokens \\
Pool weights & $K{=}3$, $\rho{=}0.20$; routed mass 0.80; each auxiliary mass 0.10 & Default auxiliary query & $p{=}0.50$, one Bernoulli draw and at most one auxiliary teacher per sequence \\
Residual proposal & $\gamma{=}0.95$, $\epsilon_q{=}0.10$, $\delta{=}10^{-3}$, $v_0{=}1.0$ & Proposal schedule & Uniform first 5\%; refresh every 50 steps from previous-step statistics \\
Normalization / clipping & Advantage normalization disabled & Estimator clipping & Advantage and importance-weight clipping disabled \\
\bottomrule
\end{tabular}
\end{table}

\begin{table}[t]
\scriptsize
\centering
\setlength{\tabcolsep}{2.0pt}
\begin{threeparttable}
\caption{Frozen teacher performance used by the multi-family study. The OPD generalist is distinct from the three MOPD specialists; recovery is undefined for teacher rows.}
\label{tab:app_teacher_results}
\begin{tabular}{lllrrrrrrrrr}
\toprule
& & & \multicolumn{3}{c}{\textbf{Instruction Following (WR \%)}} &
\multicolumn{3}{c}{\textbf{Mathematical Reasoning (Pass@1)}} &
\multicolumn{3}{c}{\textbf{Code Generation (Pass@1)}} \\
\cmidrule{4-6}\cmidrule{7-9}\cmidrule{10-12}
\textbf{Family} & \textbf{Setup} & \textbf{Domain} &
\textit{Evol-Inst} & \textit{UltraFeed} & \textit{Raw IF} &
\textit{MATH} & \textit{GSM8K} & \textit{Raw Math} &
\textit{HumanEval} & \textit{MBPP} & \textit{Raw Code} \\
\midrule
\multirow{4}{*}{Qwen2.5} & Generalist & All & 71.0 & 72.3 & 71.7 & 52.5 & 86.1 & 69.3 & 58.5 & 60.2 & 59.4 \\
 & Specialist & IF & 73.7 & 75.4 & 74.6 & 46.2 & 79.0 & 62.6 & 53.7 & 55.0 & 54.4 \\
 & Specialist & Math & 65.3 & 63.8 & 64.6 & 54.6 & 87.3 & 71.0 & 59.1 & 72.8 & 66.0 \\
 & Specialist & Code & 66.7 & 64.2 & 65.5 & 50.9 & 83.7 & 67.3 & 59.8 & 77.8 & 68.8 \\
\midrule
\multirow{4}{*}{Qwen2} & Generalist & All & 67.3 & 64.1 & 65.7 & 41.1 & 81.3 & 61.2 & 81.1 & 67.8 & 74.4 \\
 & Specialist & IF & 69.5 & 67.3 & 68.4 & 38.7 & 75.2 & 57.0 & 73.2 & 61.0 & 67.1 \\
 & Specialist & Math & 60.3 & 58.5 & 59.4 & 46.8 & 83.6 & 65.2 & 80.5 & 66.2 & 73.4 \\
 & Specialist & Code & 59.4 & 57.0 & 58.2 & 44.3 & 80.9 & 62.6 & 84.8 & 68.4 & 76.6 \\
\midrule
\multirow{4}{*}{Gemma 2} & Generalist & All & 84.3 & 82.4 & 83.4 & 39.4 & 72.3 & 55.8 & 38.4 & 63.6 & 51.0 \\
 & Specialist & IF & 85.1 & 83.9 & 84.5 & 38.5 & 69.3 & 53.9 & 34.8 & 59.2 & 47.0 \\
 & Specialist & Math & 73.2 & 76.9 & 75.1 & 41.3 & 74.1 & 57.7 & 37.8 & 63.0 & 50.4 \\
 & Specialist & Code & 74.1 & 75.9 & 75.0 & 40.1 & 72.5 & 56.3 & 40.2 & 66.0 & 53.1 \\
\bottomrule
\end{tabular}
\begin{tablenotes}\scriptsize
\item \textit{Note:} Raw IF, Raw Math, and Raw Code are recomputed as the arithmetic means of their two benchmark columns. The routed specialist of each domain defines that domain's recovery denominator; the OPD generalist is never used as a denominator for MOPD-based methods.
\end{tablenotes}
\end{threeparttable}
\end{table}

\subsection{Two-Phase Preparation and Methods}\label{app:methods}
All methods share a common two-phase training pipeline to ensure controlled, reproducible comparisons.

\textbf{Phase 1: generalist SFT.} Each student backbone is fine-tuned on the complete balanced 60k mixture with next-token cross-entropy, producing the \emph{Generalist SFT checkpoint} shared by all Phase-2 variants. For the single-teacher baseline, one copy of the teacher backbone is fine-tuned on the complete mixture and frozen as the generalist teacher; for multi-teacher methods, three copies are fine-tuned on the 20k IF, Math, and Code subsets and frozen as the specialist pool. The routing map sends each domain to its corresponding specialist, and the routing-preserving pool assigns masses $(0.80,0.10,0.10)$ to the routed and counterfactual teachers ($\rho{=}0.20$).

\textbf{Phase 2: distillation methods.} Ten configurations are evaluated across the five experiments:
\begin{itemize}
\item \textit{SFT:} the Phase-1 checkpoint itself, reported as the normalization origin.
\item \textit{OPD} \cite{agarwal2024policy,gu2023minillm}: single generalist teacher, sampled-token reverse-KL on-policy distillation, one teacher evaluation per rollout.
\item \textit{Hard MOPD} \cite{ma2026mopd,xiao2026mimo}: hard routing to the domain specialist, one teacher evaluation per rollout, and no counterfactual supervision; this is the $\rho{=}0$ boundary of the pool objective.
\item \textit{ExOPD} \cite{yang2026learning}: routed specialists with the frozen SFT checkpoint as reference and reward-extrapolation coefficient $1.25$.
\item \textit{TA-OPD} \cite{wang2026not}: routed specialist with teachability-based token selection, local support size 16, 10\% retained response tokens, and batchwise 5th--95th percentile normalization.
\item \textit{Exact Pool:} all three specialists evaluated on every rollout with masses $(0.80,0.10,0.10)$; the reference objective for the estimator analysis.
\item \textit{Random Teacher:} one teacher drawn as $J\sim\beta_x$ with estimate $\widehat m^{\mathrm{RT}}_{x,t}=\ell_{J,t}$; one evaluation per rollout.
\item \textit{Plain IS} \cite{mcbook}: uniform proposal over all three teachers with estimate $(\beta_{x,J}/q_x(J))\ell_{J,t}$; one evaluation per rollout.
\item \textit{VISTA-U:} the control-variate estimator with a uniform auxiliary proposal: the routed teacher is always evaluated and, with probability $0.50$, one of the two counterfactual teachers is sampled uniformly.
\item \textit{VISTA (ours):} VISTA-U with the uniform proposal replaced by the history-adaptive residual proposal \cite{bugallo2017adaptive} defined in the main paper.
\end{itemize}

\subsection{Training and Rollout Configuration}\label{app:training_config}
Tab.~\ref{tab:app_common_hparams} lists the common configuration. Unless overridden in Section~\ref{app:student_scale}, all students are adapted with LoRA \cite{hu2022lora} (rank 16, scaling 32, dropout 0.05) applied to every attention (Q/K/V/O) and MLP (gate/up/down) projection, and optimized with AdamW (learning rate $5{\times}10^{-5}$, $\beta_1{=}0.9$, $\beta_2{=}0.95$, weight decay $0.0$) under cosine decay with 3\% warm-up in BF16 precision. Training runs for three epochs on a 4-GPU node with an effective batch size of 128 ($4$ GPUs $\times$ 4 sequences $\times$ 8 accumulation steps) and gradient-norm clipping at $1.0$. Each prompt presentation generates one rollout (temperature $0.8$, top-$p$ $0.95$, at most 512 tokens) with vLLM-style continuous batching. Teacher log-probabilities are always evaluated on the current student-generated response, never taken from fixed teacher trajectories, and trajectory losses are normalized by the valid response-token count. Advantage normalization, advantage clipping, and importance-weight clipping are disabled so that the Exact Pool and VISTA implementations correspond directly to the detached objectives analyzed in the main paper. For VISTA, the auxiliary decision is one Bernoulli($p$) draw per sequence; when $Z=1$, one auxiliary teacher scores all valid tokens of that sequence, the residual EMA uses $\gamma{=}0.95$ with offset $\delta{=}10^{-3}$ and initialization $v_0{=}1.0$, the proposal is uniform for the first 5\% of steps, and the sampling table is rebuilt every 50 steps from previous-step statistics only.

\subsection{Evaluation Protocol and Metrics}\label{app:evaluation}
\textbf{Instruction following.} We sample five responses per prompt using temperature $0.8$, top-$p$ $0.95$, and at most 512 generated tokens with decode seeds $\{10,20,30,40,50\}$. Each response is paired with a \texttt{gpt-3.5-turbo} reference answer and evaluated by \texttt{gpt-3.5-turbo} under bidirectional pairwise judging with position swapping \cite{zheng2023judging}: the judge assesses instruction following---considering helpfulness, relevance, accuracy, depth, creativity, and detail---and returns a short rationale with a verdict of A, B, or tie (scored $1$, $0.5$, and $0$ for the evaluated student, respectively), with Winning Rate (\%) averaged across both presentation orders over valid verdicts.

\textbf{Mathematical reasoning and code generation.} Both domains use greedy decoding with at most 1024 generated tokens and report Pass@1 without self-consistency or majority voting; answers are extracted with a fixed rule-based parser. Code correctness is assessed by EvalPlus \cite{liu2023your} against held-out and mutated test cases.

\textbf{Raw scores and normalized recovery.} Raw IF, Math, and Code are arithmetic means of their two component benchmarks. For each domain $d$, normalized recovery is
\begin{align}
R_d&=\frac{S_d(\mathrm{method})-S_d(\mathrm{SFT})}
{S_d(\pi_{r(d)})-S_d(\mathrm{SFT})},\\
R_{\mathrm{avg}}&=\frac{1}{3}\sum_d R_d,
&
R_{\mathrm{worst}}&=\min_d R_d.
\end{align}
We do not clip these quantities. The denominator uses the routed specialist for the corresponding domain (Tab.~\ref{tab:app_teacher_results}), never the OPD generalist.

\textbf{Gradient probes.} The estimator analysis probes checkpoints at 0\%, 25\%, 50\%, 75\%, and 100\% of training. Each probe contains 256 approximately domain-balanced prompts, one fixed student rollout per prompt, and an Exact-Pool reference that evaluates all three teachers. We reuse the same rollout for 128 teacher-index draws from each stochastic estimator and flatten all trainable LoRA gradients before computing relative gradient MSE, gradient cosine similarity, and empirical relative bias with $\varepsilon{=}10^{-12}$. The sensitivity study uses the same protocol only at the final checkpoint. Prompt and padding tokens are masked in every probe.

\textbf{Gradient-fidelity metrics.}  Let $\widehat g$ denote an estimator's detached gradient on a probe rollout and $g_{\mathrm{Pool}}$ the Exact-Pool reference gradient on the same rollout, both flattened over all trainable LoRA parameters. Three quantities are reported. Relative gradient MSE normalizes the expected squared estimation error by the reference norm,
\begin{equation}\label{eq:app_relmse}
\operatorname{RelMSE}
=
\frac{\mathbb E\bigl[\bigl\|\widehat g-g_{\mathrm{Pool}}\bigr\|_2^2\bigr]}
{\bigl\|g_{\mathrm{Pool}}\bigr\|_2^2+\varepsilon},
\end{equation}
where the expectation averages the estimator's teacher-index draws on the fixed rollout. Gradient cosine similarity measures directional agreement,
\begin{equation}\label{eq:app_cosine}
\operatorname{Cos}
=
\mathbb E\!\left[
\frac{\bigl\langle\widehat g,g_{\mathrm{Pool}}\bigr\rangle}
{\bigl\|\widehat g\bigr\|_2\bigl\|g_{\mathrm{Pool}}\bigr\|_2+\varepsilon}
\right],
\end{equation}
and empirical relative bias measures the normalized deviation of the estimator mean from the reference direction,
\begin{equation}\label{eq:app_relbias}
\operatorname{RelBias}
=
\frac{\bigl\|\mathbb E[\widehat g]-g_{\mathrm{Pool}}\bigr\|_2}
{\bigl\|g_{\mathrm{Pool}}\bigr\|_2+\varepsilon}.
\end{equation}
For Hard MOPD there is no stochastic teacher-index expectation, so its empirical-relative-bias entry is computed as $\|g_{\mathrm{Hard}}-g_{\mathrm{Pool}}\|_2/(\|g_{\mathrm{Pool}}\|_2+\varepsilon)$ and reported as its relative directional deviation from Exact Pool.

\begin{figure}[t]
\centering
\includegraphics[width=\textwidth]{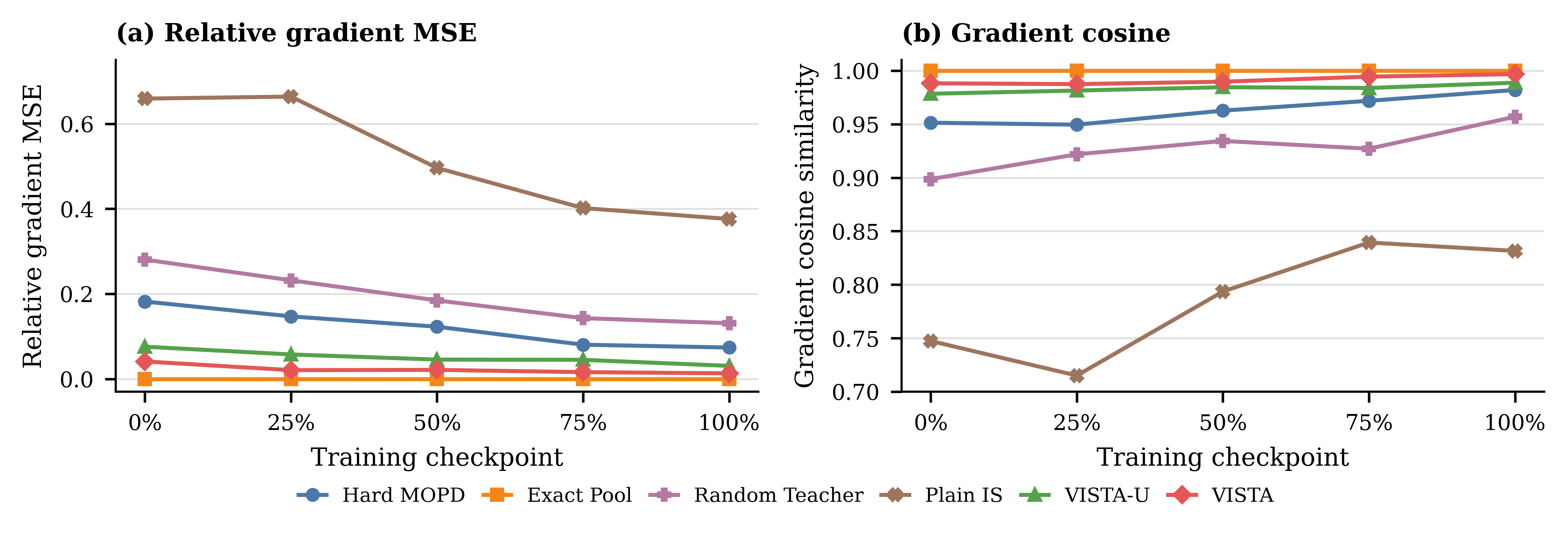}
\caption{\textbf{Checkpoint-wise estimator fidelity on Qwen2.5.} (a) Relative gradient MSE and (b) gradient cosine similarity relative to the Exact-Pool gradient. Each point averages the three seeds at the corresponding training checkpoint; no additional metric is shown.}
\label{fig:app_checkpoint_fidelity}
\end{figure}

\subsection{Experiment Protocols}\label{app:experiment_protocols}
The multi-family study evaluates SFT, OPD, Hard MOPD, ExOPD, TA-OPD, and VISTA on all three families under the balanced mixture. The estimator analysis uses Qwen2.5 and compares Hard MOPD, Exact Pool, Random Teacher, Plain IS, VISTA-U, and VISTA, reporting final-checkpoint recovery and checkpoint-wise gradient fidelity. The query-efficiency study uses Qwen2.5 to compare Hard MOPD, Exact Pool, VISTA-U, and VISTA in average teacher evaluations per rollout, Normalized Query Cost (normalized to Hard MOPD), and average normalized recovery. The sensitivity study changes only the auxiliary-query probability $p\in\{0.10,0.25,0.50,0.75,1.00\}$ for Qwen2.5 VISTA. The imbalance study compares Hard MOPD, Exact Pool, and VISTA on Qwen2.5 under the four domain ratios of Section~\ref{app:datasets}. All five core studies follow Tab.~\ref{tab:app_common_hparams} across training seeds 42, 43, and 44; full-parameter and larger-scale extensions are detailed in Section~\ref{app:student_scale}.

\section{Additional Experimental Results}\label{app:additional_results}

\subsection{Teacher Performance}\label{app:teacher_results}
Tab.~\ref{tab:app_teacher_results} reports the complete frozen teacher-by-domain performance matrix. Each domain's recovery $R_d$ uses its routed specialist and the paired-seed SFT baseline, anchored by substantial mean specialist--SFT margins across all families: $42.0/30.9/15.9$ points (IF/Math/Code) on Qwen2.5, $37.5/28.1/34.5$ on Qwen2, and $41.9/29.7/18.4$ on Gemma~2. Off-domain evaluations also exhibit clear cross-specialist heterogeneity---for instance, on Qwen2.5 Code, the IF, Math, and routed Code specialists score $54.4$, $66.0$, and $68.8$, respectively---motivating residual-adaptive auxiliary selection rather than assuming homogeneous auxiliary capability.

\subsection{Variation Across Training Seeds}\label{app:seed_results}
Tabs.~\ref{tab:benchmark_sd}--\ref{tab:seed_sweep} report seed-level variability across training seeds 42--44. In the multi-family comparison (Tab.~\ref{tab:benchmark_sd} and Tab.~\ref{tab:main_results}), VISTA surpasses ExOPD on both $R_{\mathrm{avg}}$ and $R_{\mathrm{worst}}$ for every paired seed in all three model families. In the Qwen2.5 estimator study (Tab.~\ref{tab:seed_estimators}), the recovery ordering holds on every seed, with VISTA consistently outperforming the query-matched VISTA-U control ($1.5021\pm0.0090$ versus $1.5026\pm0.0062$ queries per rollout). Across the query-probability sweep (Tab.~\ref{tab:seed_sweep}), $p=0.10$ falls below Hard MOPD on all three seeds due to $1/p$ variance amplification, whereas every $p\geq0.25$ improves mean recovery with tight seed-level dispersion at $p\geq0.50$.

\begin{table}[t]
\centering
\small
\caption{Sample standard deviations (percentage points) for the benchmark and domain means in Tab.~\ref{tab:main_results}, computed across training seeds 42--44. Each domain SD uses the three seed-level domain scores.}
\label{tab:benchmark_sd}
\setlength{\tabcolsep}{4pt}
\begin{tabular}{llrrrrrrrrr}
\toprule
Family & Method & Evol-Inst & UltraFeed & Raw IF & MATH & GSM8K & Raw Math & HumanEval & MBPP & Raw Code \\
\midrule
Qwen2.5 & SFT & 0.44 & 0.31 & 0.15 & 0.25 & 0.10 & 0.12 & 0.00 & 0.12 & 0.12 \\
 & OPD & 0.31 & 0.35 & 0.20 & 0.20 & 0.15 & 0.00 & 0.00 & 0.00 & 0.00 \\
 & Hard MOPD & 0.15 & 0.75 & 0.40 & 0.21 & 0.06 & 0.10 & 0.35 & 0.12 & 0.21 \\
 & ExOPD & 0.32 & 0.31 & 0.26 & 0.06 & 0.25 & 0.12 & 0.00 & 0.00 & 0.00 \\
 & TA-OPD & 0.26 & 0.29 & 0.29 & 0.15 & 0.10 & 0.06 & 0.00 & 0.12 & 0.12 \\
 & VISTA & 0.66 & 0.46 & 0.12 & 0.06 & 0.15 & 0.15 & 0.00 & 0.12 & 0.06 \\
\midrule
Qwen2 & SFT & 0.31 & 0.26 & 0.12 & 0.00 & 0.00 & 0.00 & 0.00 & 0.12 & 0.06 \\
 & OPD & 0.32 & 0.17 & 0.15 & 0.06 & 0.06 & 0.00 & 0.00 & 0.12 & 0.00 \\
 & Hard MOPD & 0.30 & 0.20 & 0.15 & 0.10 & 0.06 & 0.10 & 0.35 & 0.12 & 0.12 \\
 & ExOPD & 0.60 & 0.17 & 0.40 & 0.10 & 0.12 & 0.06 & 0.00 & 0.12 & 0.06 \\
 & TA-OPD & 0.36 & 0.36 & 0.25 & 0.06 & 0.15 & 0.06 & 0.00 & 0.00 & 0.00 \\
 & VISTA & 0.29 & 0.44 & 0.15 & 0.06 & 0.12 & 0.00 & 0.35 & 0.12 & 0.12 \\
\midrule
Gemma 2 & SFT & 0.35 & 0.38 & 0.15 & 0.17 & 0.15 & 0.00 & 0.35 & 0.12 & 0.12 \\
 & OPD & 0.12 & 0.40 & 0.15 & 0.15 & 0.12 & 0.00 & 0.35 & 0.20 & 0.12 \\
 & Hard MOPD & 0.38 & 0.42 & 0.12 & 0.10 & 0.15 & 0.12 & 0.35 & 0.20 & 0.26 \\
 & ExOPD & 0.32 & 0.57 & 0.15 & 0.10 & 0.12 & 0.00 & 0.00 & 0.12 & 0.06 \\
 & TA-OPD & 0.17 & 0.38 & 0.20 & 0.21 & 0.06 & 0.12 & 0.00 & 0.12 & 0.06 \\
 & VISTA & 0.23 & 0.40 & 0.23 & 0.12 & 0.12 & 0.12 & 0.00 & 0.12 & 0.00 \\
\bottomrule
\end{tabular}
\end{table}

\begin{table}[t]
\centering
\small
\caption{Qwen2.5 recovery, final-probe fidelity, and teacher queries per rollout. Entries with uncertainty give the mean $\pm$ sample SD over seeds 42--44. The final column measures directional deviation for Hard MOPD and empirical relative bias for the sampling estimators. Exact Pool is the probe reference.}
\label{tab:seed_estimators}
\setlength{\tabcolsep}{2pt}
\begin{tabular}{lcccccc}
\toprule
Method & Queries & $R_{\mathrm{avg}}$ & $R_{\mathrm{worst}}$ & RelMSE & Cosine & Rel.\ bias \\
\midrule
Hard MOPD & 1 & $0.3358\pm0.0070$ & $0.2144\pm0.0016$ & $0.0739\pm0.0342$ & $0.9819\pm0.0153$ & $0.2673\pm0.0608$ \\
Random Teacher & 1 & $0.3607\pm0.0011$ & $0.2494\pm0.0010$ & $0.1310\pm0.0375$ & $0.9569\pm0.0065$ & $0.0307\pm0.0048$ \\
Plain IS & 1 & $0.3743\pm0.0024$ & $0.2550\pm0.0020$ & $0.3760\pm0.0372$ & $0.8316\pm0.0449$ & $0.0496\pm0.0120$ \\
VISTA-U & $1.5026\pm0.0062$ & $0.4256\pm0.0021$ & $0.2872\pm0.0019$ & $0.0308\pm0.0046$ & $0.9887\pm0.0054$ & $0.0125\pm0.0020$ \\
VISTA & $1.5021\pm0.0090$ & $0.4454\pm0.0013$ & $0.3028\pm0.0026$ & $0.0132\pm0.0070$ & $0.9967\pm0.0020$ & $0.0120\pm0.0022$ \\
Exact Pool & 3 & $0.4576\pm0.0004$ & $0.3157\pm0.0027$ & $0.0000\pm0.0000$ & $1.0000\pm0.0000$ & $0.0000\pm0.0000$ \\
\bottomrule
\end{tabular}
\end{table}

\begin{table}[t]
\centering
\small
\caption{Effect of the auxiliary-query probability on Qwen2.5. Queries are expectations per rollout. Recovery and final-probe fidelity are means $\pm$ sample SD over seeds 42--44.}
\label{tab:seed_sweep}
\begin{tabular}{rccccc}
\toprule
$p$ & Queries & $R_{\mathrm{avg}}$ & $R_{\mathrm{worst}}$ & RelMSE & Grad.\ cos \\
\midrule
0.10 & 1.10 & $0.2376\pm0.0342$ & $0.1362\pm0.0278$ & $0.0786\pm0.0369$ & $0.9447\pm0.0064$ \\
0.25 & 1.25 & $0.3864\pm0.0156$ & $0.2355\pm0.0174$ & $0.0458\pm0.0274$ & $0.9775\pm0.0031$ \\
0.50 & 1.50 & $0.4454\pm0.0013$ & $0.3028\pm0.0026$ & $0.0132\pm0.0070$ & $0.9967\pm0.0020$ \\
0.75 & 1.75 & $0.4497\pm0.0069$ & $0.3151\pm0.0047$ & $0.0072\pm0.0034$ & $0.9980\pm0.0015$ \\
1.00 & 2.00 & $0.4591\pm0.0048$ & $0.3194\pm0.0052$ & $0.0055\pm0.0034$ & $0.9989\pm0.0009$ \\
\bottomrule
\end{tabular}
\end{table}

\subsection{Estimator Fidelity over Training}\label{app:checkpoint_fidelity}
Across the five Qwen2.5 training probes (0\%, 25\%, 50\%, 75\%, and 100\% of updates; Fig.~\ref{fig:app_checkpoint_fidelity}), VISTA achieves mean RelMSE of $0.0412$, $0.0208$, $0.0213$, $0.0161$, and $0.0132$, improving upon VISTA-U ($0.0759$, $0.0576$, $0.0455$, $0.0450$, and $0.0308$) at every checkpoint and on every paired seed, culminating in a 57.1\% final-probe reduction. Exact Pool is the deterministic reference, whereas Hard MOPD's trajectory reflects deterministic route-direction discrepancy rather than stochastic teacher-index error.

\subsection{End-to-End Training Cost}\label{app:elapsed_cost}
To complement query-count complexity with systems-level cost, we timed end-to-end Qwen2.5 7B$\to$1.5B distillation over the 60,000-prompt, three-epoch schedule on four NVIDIA A100 80GB GPUs with fixed teacher placement and microbatching. Wall-clock training required approximately $5.6$~h for Hard MOPD ($1.0000$ query/rollout), $6.3$~h for VISTA ($1.5021\pm0.0090$ queries/rollout), and $8.0$~h for Exact Pool ($3.0000$ queries/rollout). VISTA thus reduces realized teacher queries by $49.9\%$ and elapsed training time by $21.3\%$ ($1.27\times$ speedup) relative to Exact Pool while retaining $97.3\%$ of its average recovery ($0.4454$ versus $0.4576$); the smaller wall-clock than query-count reduction reflects shared student rollout generation and parameter updates.

All three runs exhibited a ${\sim}25$~GiB peak GPU working-memory budget: frozen teachers require neither gradients nor optimizer states and remain co-resident across methods, so additional teacher evaluations add microbatched scoring passes rather than resident model memory, while VISTA's $O(MK)$ residual and proposal tables incur negligible overhead. Because each teacher query scores all valid response tokens on the rollout, expected teacher-scored tokens scale proportionally to realized queries (Tab.~\ref{tab:seed_estimators}), with VISTA-U serving as the query-matched control for adaptive allocation under equal prompt presentations.

\subsection{Full-Parameter and Larger-Student Comparisons}\label{app:student_scale}
To verify that VISTA's stochastic residual updates do not rely on low-rank LoRA regularization and generalize beyond compact students, Tab.~\ref{tab:student_scale} evaluates full-parameter Qwen2.5 7B$\to$1.5B distillation and larger-scale Qwen2.5 14B$\to$7B distillation across three domain specialists. Under full-parameter optimization, VISTA converges stably and raises $(R_{\mathrm{avg}},R_{\mathrm{worst}})$ from $(0.3431,0.2226)$ under Hard MOPD to $(0.4894,0.3419)$, closely tracking Exact Pool $(0.5006,0.3581)$. At the 14B$\to$7B scale, VISTA similarly improves $(R_{\mathrm{avg}},R_{\mathrm{worst}})$ from $(0.6784,0.4573)$ to $(0.7541,0.5195)$ (Exact Pool: $(0.7936,0.5243)$), outperforming Hard MOPD on every raw domain score in both regimes.

\begin{table}[t]
\centering
\small
\caption{Full-parameter (7B$\to$1.5B) and larger-scale (14B$\to$7B) Qwen2.5 distillation across three specialist teachers. Raw domain scores are in percentage points.}
\label{tab:student_scale}
\begin{tabular}{llrrrrr}
\toprule
Teacher $\to$ student & Method & Raw IF & Raw Math & Raw Code & $R_{\mathrm{avg}}$ & $R_{\mathrm{worst}}$ \\
\midrule
7B $\to$ 1.5B (full parameter) & Hard MOPD & 56.3 & 46.9 & 56.8 & 0.3431 & 0.2226 \\
 & Exact Pool & 59.3 & 51.1 & 61.0 & 0.5006 & 0.3581 \\
 & VISTA & 59.1 & 50.6 & 60.8 & 0.4894 & 0.3419 \\
\midrule
14B $\to$ 7B & Hard MOPD & 71.5 & 67.8 & 60.6 & 0.6784 & 0.4573 \\
 & Exact Pool & 75.9 & 72.3 & 70.7 & 0.7936 & 0.5243 \\
 & VISTA & 75.3 & 71.8 & 69.4 & 0.7541 & 0.5195 \\
\bottomrule
\end{tabular}
\end{table}

\subsection{Full Domain-Imbalance Results}\label{app:imbalance_results}
Tab.~\ref{tab:app_imbalance_results} gives the complete imbalance-study results, including the raw IF, Math, and Code scores that the main-text panel omits.

\begin{table}[t]
\scriptsize
\centering
\setlength{\tabcolsep}{1.5pt}
\caption{Domain-imbalance robustness on Qwen2.5. Best results within each ratio are \textbf{bold}.}
\label{tab:app_imbalance_results}
\resizebox{\linewidth}{!}{%
\begin{tabular}{llccccccccccc}
\toprule
& & \multicolumn{3}{c}{\textbf{Instruction Following (WR \%)}} &
\multicolumn{3}{c}{\textbf{Mathematical Reasoning (Pass@1)}} &
\multicolumn{3}{c}{\textbf{Code Generation (Pass@1)}} &
\multicolumn{2}{c}{\textbf{Capability Recovery}} \\
\cmidrule{3-5}\cmidrule{6-8}\cmidrule{9-11}\cmidrule{12-13}
\textbf{IF:Math:Code} & \textbf{Method} &
\textit{Evol-Inst} & \textit{UltraFeed} & \textit{Raw IF} &
\textit{MATH} & \textit{GSM8K} & \textit{Raw Math} &
\textit{HumanEval} & \textit{MBPP} & \textit{Raw Code} &
$\mathbf{R_{\mathrm{avg}}}\uparrow$ & $\mathbf{R_{\mathrm{worst}}}\uparrow$ \\
\midrule
\multirow{3}{*}{1:1:1} & Hard MOPD & 51.4 & 60.6 & 56.0 & 30.0 & 63.3 & 46.7 & 48.0 & 65.3 & 56.6 & $0.336\pm0.007$ & $0.214\pm0.002$ \\
 & Exact Pool & \textbf{54.2} & \textbf{63.8} & \textbf{59.0} & \textbf{33.2} & \textbf{66.4} & \textbf{49.8} & \textbf{52.4} & \textbf{67.0} & \textbf{59.7} & $\mathbf{0.458\pm0.000}$ & $\mathbf{0.316\pm0.003}$ \\
 & VISTA & 53.3 & 63.4 & 58.4 & 32.9 & 65.9 & 49.4 & 52.4 & 66.7 & 59.6 & $0.445\pm0.001$ & $0.303\pm0.003$ \\
\midrule
\multirow{3}{*}{8:1:1} & Hard MOPD & 57.1 & 67.6 & 62.4 & 27.5 & 57.7 & 42.6 & 44.5 & 62.3 & 53.4 & $0.275\pm0.003$ & $0.033\pm0.007$ \\
 & Exact Pool & \textbf{57.6} & \textbf{67.5} & \textbf{62.6} & \textbf{31.1} & \textbf{64.3} & \textbf{47.7} & \textbf{49.8} & \textbf{63.8} & \textbf{56.8} & $\mathbf{0.402\pm0.007}$ & $\mathbf{0.244\pm0.005}$ \\
 & VISTA & 57.5 & 67.1 & 62.3 & 30.9 & 63.8 & 47.3 & 49.4 & 63.6 & 56.5 & $0.390\pm0.006$ & $0.223\pm0.011$ \\
\midrule
\multirow{3}{*}{1:8:1} & Hard MOPD & 44.0 & 54.2 & 49.1 & 37.0 & 69.2 & 53.1 & 45.1 & 61.2 & 53.2 & $0.278\pm0.004$ & $0.021\pm0.007$ \\
 & Exact Pool & \textbf{49.5} & \textbf{60.4} & \textbf{55.0} & \textbf{37.2} & \textbf{69.4} & \textbf{53.3} & \textbf{50.6} & \textbf{63.9} & \textbf{57.2} & $\mathbf{0.412\pm0.003}$ & $\mathbf{0.274\pm0.006}$ \\
 & VISTA & 49.1 & 60.3 & 54.7 & 37.1 & 69.0 & 53.0 & 50.0 & 63.3 & 56.6 & $0.394\pm0.000$ & $0.236\pm0.002$ \\
\midrule
\multirow{3}{*}{1:1:8} & Hard MOPD & 47.6 & 55.5 & 51.5 & 27.5 & 60.6 & 44.1 & 55.5 & 69.6 & 62.6 & $0.395\pm0.002$ & $0.128\pm0.004$ \\
 & Exact Pool & \textbf{49.7} & \textbf{60.4} & \textbf{55.1} & \textbf{31.8} & \textbf{64.3} & \textbf{48.0} & \textbf{55.7} & \textbf{70.1} & \textbf{62.9} & $\mathbf{0.473\pm0.003}$ & $\mathbf{0.258\pm0.006}$ \\
 & VISTA & 49.3 & 59.8 & 54.6 & 31.6 & 63.8 & 47.7 & 55.3 & 69.7 & 62.5 & $0.457\pm0.004$ & $0.246\pm0.006$ \\
\bottomrule
\end{tabular}%
}
\par\smallskip
\begin{minipage}{\linewidth}
\textit{Note:} Capability recovery entries report mean $\pm$ sample SD across seeds 42--44; benchmark and raw domain scores are three-seed means. Each mixture contains 60,000 prompt presentations; skewed mixtures sample with replacement from the fixed 20k domain subsets. The frozen Qwen2.5 teacher scores are identical to the Qwen2.5 rows in Tab.~\ref{tab:app_teacher_results}.
\end{minipage}
\end{table}

\FloatBarrier
\section{Limitations}\label{app:limitations}
Several scope conditions frame our findings and point to future extensions. First, while VISTA's $1+p$ expected query count and uniform-weight residual-coefficient ceiling hold for arbitrary pool size $K$, our empirical evaluation focuses on three same-family specialists with compatible tokenization and domain-label routing; empirically characterizing cold-start coverage, reliability-aware $(\rho,\nu)$ allocation under weak or conflicting teachers, heterogeneous tokenizers, and learned prompt-level routers at larger $K$ remains an important next step. Second, although downstream recovery is validated across three model families as well as full-parameter (7B$\to$1.5B) and larger-scale (14B$\to$7B) Qwen2.5 settings, the checkpoint gradient probes, wall-clock benchmarks, and query-budget ablations focus on Qwen2.5 7B$\to$1.5B, where realized latency and peak memory also depend on teacher placement and microbatching.

On the theoretical side, Theorem~\ref{thm:unbiased} establishes exact conditional unbiasedness for the unclipped, detached sampled-token OPD update rather than sequence-level differentiation through rollout generation; Corollary~\ref{cor:convergence} additionally assumes bounded conditional variance, whereas clipping heavy-tailed importance weights would trade exact unbiasedness for bounded updates, and Theorem~\ref{thm:optimal_proposal} characterizes a tokenwise oracle approximated at the sequence level by historical RMS residuals. Finally, instruction-following Winning Rates rely on pairwise \texttt{gpt-3.5-turbo} judging, which may reflect judge-specific stylistic preferences.
\end{document}